\documentclass[journal ]{new-aiaa}
\usepackage[utf8]{inputenc}
\usepackage{textcomp}

\usepackage{graphicx}
\usepackage{amsmath}
\usepackage[version=4]{mhchem}
\usepackage{siunitx}
\usepackage{longtable,tabularx}
\title{A Generative Framework for
Angles-only Cislunar Orbit
Determination}

\author{Walther Litteri \footnote{PhD Candidate, Aerospace Centre of Excellence, walther.litteri@strath.ac.uk} and Massimiliano Vasile \footnote{Full Professor and Director, Aerospace Centre of Excellence, massimiliano.vasile@strath.ac.uk, Associate Fellow, AIAA}}
\affil{University of Strathclyde, Glasgow, United Kingdom, G1 1XQ}
\begin{document}

\maketitle

\begin{abstract}
This work advances the field of Generative Astrodynamics by extending generative modeling to the problem of angles-only orbit determination in the cislunar environment. The estimation problem is expressed as conditional density estimation, whereby the probability distribution of the target state is inferred from short observation tracklets. A geometry-informed representation of the target state is introduced to account for the intrinsic constraints of the observation geometry, combining range and range rate with tangent-space corrections to the line-of-sight direction and its time derivative. A conditional normalizing flow is trained on observations associated with different families of periodic orbits in the Earth--Moon system. The probabilistic calibration of the learned distribution is assessed on previously unseen orbital solutions, demonstrating the capability of the model to generate statistically representative state hypotheses. Numerical experiments demonstrate that the proposed methodology provides substantially more accurate initial state estimates than a conventional admissible region approach, with this advantage being preserved following nonlinear least-squares refinement. Beyond the initialization of conventional estimation algorithms, the availability of a generative representation of the conditional state distribution enables nonlinear uncertainty propagation and offers promising perspectives for sequential orbit determination.
\end{abstract}





\section{Introduction}
The problem of recovering the orbit followed by a body in space is arguably one of the first scientific problems ever formulated. With the advent of space exploration and the growing exploitation of the space environment, this problem has also become central to the engineering community, which requires reliable methods to estimate the state of a spacecraft from observational data. This field of research is known as \textit{Orbit Determination} (OD). The literature further distinguishes between different operational scenarios depending on the phase of the mission \cite{vallado_fundamentals_2013}. In particular, when orbit estimation is performed at the very beginning of operations, e.g., immediately after launch or following a critical recovery phase, the problem is referred to as Initial Orbit Determination (IOD). A key difference between standard OD and IOD lies in the availability of prior information. In routine OD operations, additional data may be available from previously estimated states or measurements provided by onboard instruments. When such information is unavailable, as in the case of newly launched spacecraft or uncooperative objects, the IOD problem becomes significantly more challenging.

Over the past decades, interest in space operations in the cislunar environment has increased considerably. The presence of water ice in permanently shadowed craters near the lunar South Pole makes the Moon an attractive location for future scientific and commercial activities \cite{anand_lunar_2010}. International initiatives, such as the Artemis program, aim to establish a sustained human presence on the lunar surface. The pursuit of these objectives is expected to foster the development of a broader cislunar infrastructure, comprising spacecraft dedicated to scientific observations, communication, navigation, and logistical support. In this context, the development of reliable capabilities for spacecraft tracking and state estimation becomes increasingly relevant, both for mission operations and Space Situational Awareness (SSA).

Operating in the cislunar environment introduces several additional challenges compared to conventional Earth-orbiting missions. The large distances involved complicate spacecraft tracking and communication, while the gravitational interactions between the Earth and the Moon give rise to complex dynamical behaviors. The OD problem is further complicated by the absence of a dedicated operational Global Navigation Satellite System (GNSS) in the cislunar region and by the limited availability of tracking measurements. These challenges become particularly relevant when dealing with uncooperative objects, for which ground-based optical observations may constitute the primary source of information.

In this context, Liu et al.~\cite{liu_initial_2024} proposed a Differential Algebra Initial Orbit Determination (DAIOD) algorithm based on the dynamics of the Circular Restricted Three-Body Problem (CR3BP), enforcing velocity continuity at the central observation epoch through the solution of two perturbed Lambert problems. To provide suitable initial state estimates, the authors introduced an admissible region approach based on the estimation of the attributable from a second-order polynomial fit of the angular observations, hereafter referred to as the Quadratic Attributable and Admissible Region (QA-AR) method. The unknown range and range rate are constrained within an admissible region constructed by imposing bounds on quantities characterizing the orbital environment, including the Jacobi constant and the geocentric two-body specific energy. This formulation allows prior knowledge of the orbital environment to be exploited in the initialization of the estimation algorithm. The authors demonstrated the effectiveness of this initialization strategy through a comparative assessment against conventional Earth- and Moon-centered formulations of Gauss' method, establishing the relevance of admissible region methodologies for IOD in non-Keplerian dynamical environments. Nevertheless, the admissible region defines the domain of plausible solutions without explicitly characterizing their relative statistical likelihood. An interesting finding of their investigation was the existence of up to four distinct IOD solutions compatible with the same observation tracklet. The multiplicity of solutions was subsequently investigated by Liu et al.~\cite{liu_multiple_2025} through an extension of Laplace's method accounting for lunar gravitational perturbations, further highlighting the potential nonuniqueness of the angles-only IOD problem in the cislunar environment. Heidrich and Holzinger~\cite{heidrich_universal_2025} formulated the estimation problem using sparse-grid collocation, replacing explicit numerical propagation with an implicit transcription of the dynamics. More recently, Jo et al.~\cite{jo_differential_2026} proposed a computationally efficient differential corrections algorithm based on three angular observations, while Song {et al.~\cite{song_cislunar_2026} investigated a multi-constrained optimization framework combining measurement, dynamical, and orbital constraints. Conventional OD approaches are generally framed within a statistical estimation setting, relying on techniques such as nonlinear least-squares estimation and sequential filtering, including the Extended Kalman Filter (EKF). More recently, Machine Learning (ML) techniques have been integrated into statistical estimation frameworks to account for uncertainties in the dynamical model, e.g. through nonlinear latent force models \cite{hartikainen_state-space_2012, caldas_machine_2024}. 

A different class of approaches is based on Physics-Informed Neural Networks (PINNs), which incorporate knowledge of the underlying physical laws into the training procedure \cite{wang_experts_2023, watson_machine_2025}. In the context of OD, Scorsoglio et al.~\cite{scorsoglio_physic-informed_2023} introduced the Physics-Informed Orbit Determination (PIOD) methodology, formulating the estimation problem through the optimization of an Extreme Learning Machine (ELM), which provides a continuous parametric representation of the target trajectory over the observation interval. The model is trained by simultaneously minimizing measurement and dynamical residuals, without requiring an explicit initial state estimate or numerical integration of the equations of motion. The methodology was subsequently applied to angles-only OD in the cislunar environment, including the estimation of spacecraft manoeuvres \cite{scorsoglio_physics-informed_2023}, and further investigated using real optical observations of objects operating beyond geosynchronous orbit \cite{scorsoglio_xgeo_2026}. Badura et al.~\cite{badura_convergence_2025} investigated the convergence properties of physics-informed estimators in the cislunar environment and introduced a methodology for uncertainty quantification. Their results highlighted the sensitivity of the estimation accuracy to the initialization of the trajectory estimate, as well as the possibility of obtaining dynamically consistent solutions that reproduce the observations without accurately recovering the true target state. Although these methodologies introduce a neural representation of the target trajectory and allow for uncertainty quantification, the estimation process still requires the optimization of a neural network for each newly observed trajectory. Moreover, the convergence toward a nominal solution does not necessarily resolve the ambiguity associated with the existence of multiple dynamically plausible states. The ambiguity of the angles-only IOD problem has more recently motivated the development of multi-hypothesis estimation strategies. Badura et al.~\cite{badura_multi-hypothesis_2026} proposed a framework integrating ML and image processing techniques into admissible region analysis to assess the uniqueness of the IOD solution and guide the selection of the estimation algorithm. When multiple plausible solutions are identified, additional observations can be employed to discriminate between competing hypotheses. A probabilistic formulation of cislunar IOD has also been investigated by Paranjape et al.~\cite{paranjape_probabilistic_2026}, who generated ensembles of initial state estimates through Monte Carlo sampling of angular measurement uncertainties and prescribed range distributions, followed by kinematic polynomial fitting. The resulting particle ensemble is used to initialize a Particle Gaussian Mixture filter for sequential OD.

The methodologies reviewed so far highlight three fundamental challenges in angles-only cislunar IOD: the identification of suitable initial state estimates without prior knowledge of the specific target orbit, the potential multiplicity of solutions compatible with the available observations, and the characterization of the associated state uncertainty. Conventional admissible region approaches exploit prior knowledge of the orbital environment through prescribed physical bounds, while physics-informed estimators and multi-hypothesis methodologies rely on observation-specific numerical procedures to identify plausible solutions. Probabilistic approaches based on Monte Carlo sampling, on the other hand, require assumptions on the probability distributions of the unobserved quantities.

The motivation for adopting a generative approach in this work is to address these challenges within a unified probabilistic framework. Rather than prescribing admissibility bounds, estimating a single nominal state, or constructing a distribution of candidate solutions for each newly acquired observation tracklet, the proposed approach aims to directly learn the conditional probability distribution of the target state given the observations. This allows prior knowledge of the orbital environment to be exploited not only in constraining the domain of plausible solutions but also in characterizing their relative statistical plausibility. Unlike conventional ML regression models, a conditional generative model can accommodate multiple competing state hypotheses while retaining a continuous representation of the associated uncertainty. Furthermore, by transferring part of the computational effort to an offline training procedure, candidate state estimates can be directly generated without requiring an initial state guess or prior identification of the target orbital family.

Generative Artificial Intelligence (AI) encompasses deep learning approaches aimed at modeling probability distributions and generating samples from them. Applications of this framework span a variety of domains, including the generation of text, images, and audio \cite{manduchi_challenges_2025}. In astrophysics, Dax et al.~\cite{dax_real-time_2021} demonstrated the potential of neural posterior estimation for gravitational-wave parameter inference, training a conditional generative model on simulated observations to approximate the posterior distribution of the underlying physical parameters. Their methodology enables rapid probabilistic inference upon acquisition of new observations, transferring a substantial portion of the computational burden from the inference stage to the offline training procedure.
In astrodynamics, within the emerging field of \textit{Generative Astrodynamics}, previous works by the present authors and their collaborators have investigated the application of Variational Autoencoders (VAEs) to the analysis and generation of periodic orbits in the CR3BP \cite{litteri_generation_2026}. Generative approaches based on Normalizing Flow models have also been employed by Wilson and Vasile~\cite{wilson_generating_2026} for the identification and characterization of equilibrium solutions in the $N$-body problem.

This work extends the paradigm of Generative Astrodynamics from the generation of solutions of dynamical systems to their inference from observational data, with applications to orbit determination in the cislunar environment. The problem is formulated as a conditional density estimation task, whereby a Normalizing Flow model is trained to approximate the conditional probability distribution of the target state given a short tracklet of angles-only observations. The principal contribution of this work lies in the generative representation of the inverse estimation problem, enabling the direct generation and probabilistic characterization of multiple candidate state hypotheses. The learned conditional distribution is investigated both as a means of providing accurate initial state estimates for conventional OD algorithms and as a probabilistic representation of the target state for uncertainty quantification, nonlinear uncertainty propagation, and sequential estimation.

Learning the conditional distribution of the target state is a challenging task, particularly given the different degrees of observability of the state components and the sensitivity of conventional estimation algorithms to their initialization. To address these challenges, a novel representation of the target state is derived from the underlying geometry of the OD problem. Rather than directly modeling the conditional distribution of the Cartesian state, the proposed formulation exploits the geometrical information available from the observations, parametrizing the target state in terms of the range, range rate, and corrections to the estimated line-of-sight direction and its time derivative. This representation facilitates the learning of the conditional distribution while preserving the degrees of freedom necessary to characterize the uncertainty in the target state. 

The probabilistic calibration of the learned distribution is assessed on observations associated with previously unseen orbital solutions. The numerical investigation focuses primarily on the accuracy and probabilistic consistency of the learned conditional distribution; its effectiveness as an initial state estimator is assessed against the QA-AR approach. The latter is selected as a representative state-of-the-art initialization strategy for angles-only cislunar IOD, whose effectiveness has previously been demonstrated through comparisons with conventional initialization techniques. Furthermore, this benchmark enables a controlled comparison of two fundamentally different strategies for exploiting prior knowledge of the orbital environment: through explicitly prescribed admissibility bounds or through a learned conditional probability distribution. The comparison is therefore conducted at the level of initial state generation, adopting the same refinement procedure for both approaches to isolate the contribution of the respective initialization strategies. The numerical results demonstrate that the proposed generative approach provides substantially more accurate initial state estimates, with this advantage being preserved following refinement.

The remainder of the paper is structured as follows. Section~\ref{sec:od_problem} introduces the cislunar OD problem, describing the dynamical and measurement models, the observation scenario, and conventional estimation techniques adopted for comparison. Section~\ref{sec:generative_framework} presents the proposed generative framework, detailing the geometry-informed representation of the observations and target state, the architecture of the generative model, and the candidate selection strategies. Section~\ref{sec:results} illustrates the numerical results, assessing the probabilistic calibration of the learned conditional distribution, the accuracy of the generated initial state estimates, and the resulting performance of the nonlinear estimation algorithm. Section~\ref{sec:discussion} discusses further applications of the proposed methodology, including nonlinear uncertainty propagation and an exploratory extension of the generative framework to sequential OD. Finally, Section~\ref{sec:conclusions} offers concluding remarks and directions for future research.

\section{CISLUNAR ORBIT DETERMINATION}
\label{sec:od_problem}
In this work, the Orbit Determination (OD) problem is formulated as the estimation of the target state vector $\mathbf{X}_{\mathrm{ref}} \in\mathbb{R}^6$ at a reference epoch $t_{\mathrm{ref}}$. The target object is observed over an observation arc comprising $N_{\mathrm{obs}}$ measurements acquired at successive time instants $t_i$, $i=1,\ldots,N_{\mathrm{obs}}$. The available observables consist exclusively of angular measurements, namely, the local azimuth and elevation angles, denoted by $\theta_i$ and $\varphi_i$, respectively. The observer is located at a fixed position in the Earth-fixed reference frame, corresponding to the Cebreros Ground Station (near Madrid, Spain), operated by the European Space Agency (ESA). The geographical coordinates of the observer, together with the standard deviations of the angular measurement errors, $\sigma_\theta$ and $\sigma_\varphi$, are reported in Table \ref{tab:od_antenna}. A schematic representation of the OD scenario is provided in Fig. \ref{fig:od_1}. \\ The proposed generative OD framework is designed to provide informed initial state estimates, which are subsequently refined using a Nonlinear Least-Squares Estimation (NLSE) algorithm. The following subsections introduce the underlying dynamical and measurement models, characterize the orbital solutions considered in this work, and describe the numerical estimation procedure adopted for state refinement.
\begin{figure}[!tbp]
	\centering \includegraphics[width=0.5\linewidth]{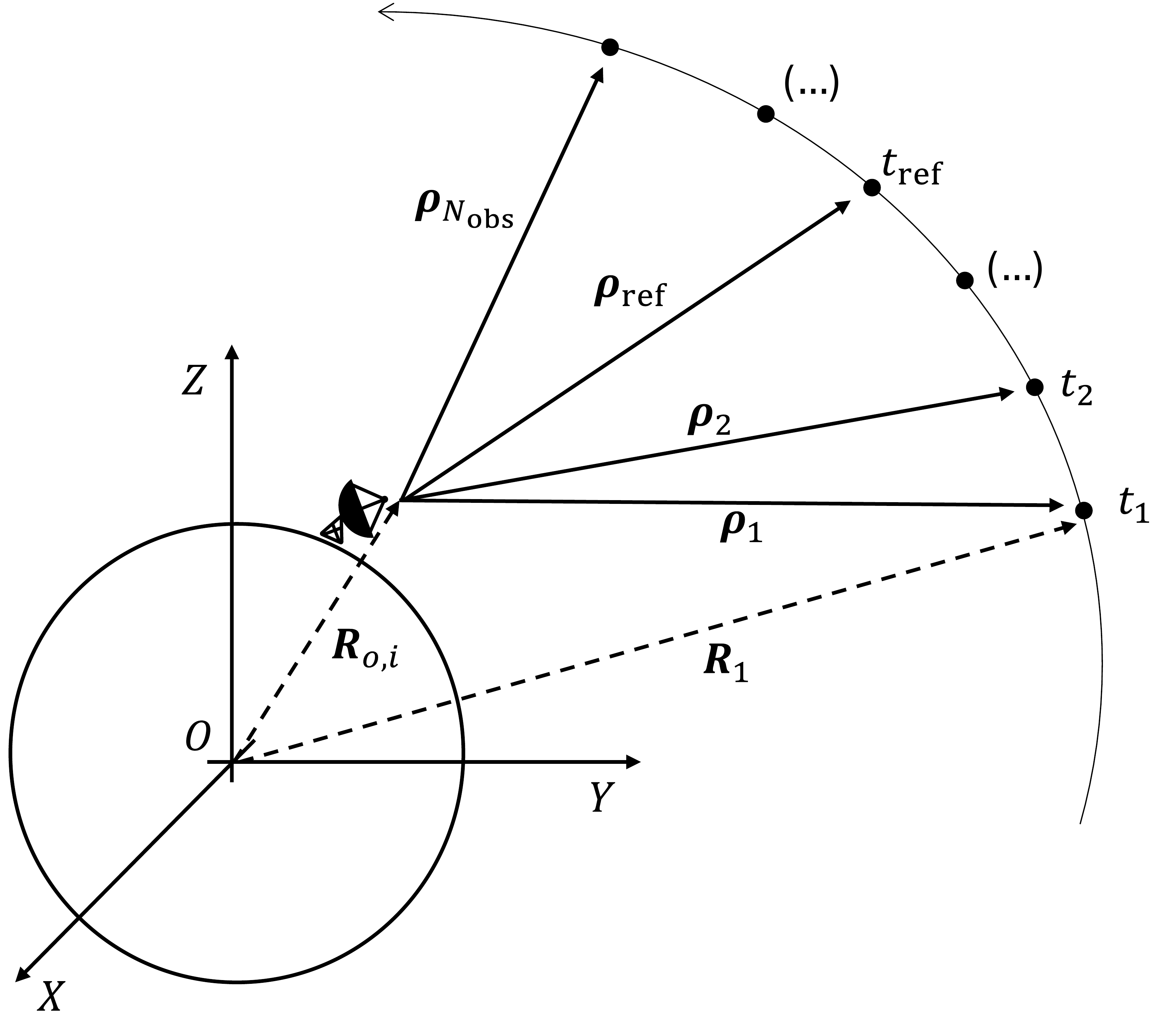}
	\caption{Orbit Determination problem by Angles-Only measurements in the ECI Reference Frame.}
	\label{fig:od_1}
\end{figure}
\begin{table}[htbp]
    \caption{Information on the observer's location and features}
   \label{tab:od_antenna}
        \centering 
   \begin{tabular}{c | l l } 
      \hline 
      Quantity    &Value & \\
      \hline 
       Latitude & 40.4528&(deg)\\
        Longitude &4.3675  & (deg) \\
       Altitude &  794 & (m)\\
      $\sigma_{\theta}$& \num{5e-5} & (rad) \\
      $\sigma_{\varphi}$  &\num{5e-5} & (rad)\\
      \hline
   \end{tabular}
\end{table}
\subsection{Orbital Environment}
The target objects considered in the present OD problem are assumed 
to move along periodic orbits in the Earth--Moon system. Seven orbital 
families are considered, namely, the northern and southern Halo families 
and the planar Lyapunov families associated with the collinear Euler-Lagrange equilibrium points $L_1$ and $L_2$, together with the family of Distant Retrograde  Orbits (DROs) about the Moon. The periodic solutions are retrieved from the NASA Jet Propulsion Laboratory (JPL) Three-Body Periodic Orbits database\footnote{\url{https://ssd.jpl.nasa.gov/tools/periodic_orbits.html}}. This selection is intended to provide a sufficiently rich orbital environment, encompassing a variety of orbital geometries, characteristic timescales, and dynamical regimes, thereby enabling the assessment of the proposed OD framework under diverse dynamical and observational conditions. A representative selection of 100 orbits from each family is depicted in Fig.~\ref{fig:orbits_syn} in the noninertial synodic frame. 
\begin{figure}[!tbp]
	\centering \includegraphics[width=0.5\linewidth]{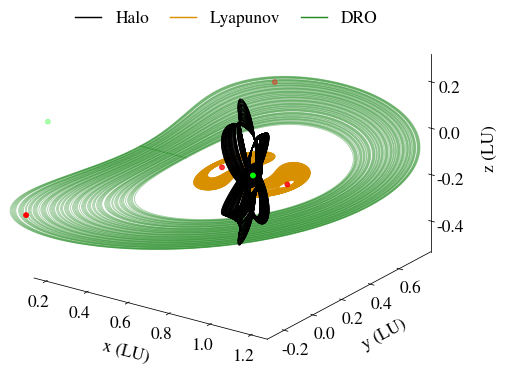}
	\caption{Representative trajectories from each orbital family, 
propagated over their respective orbital periods in the 
synodic reference frame.}
	\label{fig:orbits_syn}
\end{figure}

The motion of the target objects is modeled within the
Earth-Moon Circular Restricted Three-Body Problem
(CR3BP), characterized by the mass parameter
$\mu$. The adoption of this dynamical model is motivated by the short duration of the observation windows considered in this work, allowing the dominant gravitational interactions to be captured without introducing the additional complexity of higher-fidelity dynamical models. The Equations of Motion (EOM) are
expressed in nondimensional units in the synodic reference frame $Oxyz$, centered at the
center of mass of the system, with the $x$-axis
directed from the Earth toward the Moon, the $z$-axis
aligned with the angular momentum vector of the primaries,
and the $y$-axis completing the right-handed reference
frame \cite{ross_dynamical_2022}:
\begin{subequations}
\label{eq:eom_CR3BP}
\begin{align}
    \ddot{x} &= 2\dot{y} + U_x, \\
    \ddot{y} &= -2\dot{x} + U_y, \\
    \ddot{z} &= U_z.
\end{align}
\end{subequations}
The state vector
$\mathbf{x}=[x,y,z,\dot{x},\dot{y},\dot{z}]^T
\in \mathbb{R}^6$
collects the position and velocity components of the
massless particle in the synodic reference frame.
The quantities $U_x$, $U_y$, and $U_z$ denote the
components of the gradient of the pseudopotential
function $U(x,y,z)$:
\begin{equation*}
\label{eq:potential}
    U(x,y,z) = \frac{1}{2}(x^2+y^2)
    + \frac{1-\mu}{r_1}
    + \frac{\mu}{r_2}
    + \frac{1}{2}\mu(1-\mu),
\end{equation*}
where $r_1$ and $r_2$ denote the distances between the
massless particle and the two primary bodies:
\begin{align*}
    r_1 &= \sqrt{(x+\mu)^2+y^2+z^2}, \\
    r_2 &= \sqrt{(x-1+\mu)^2+y^2+z^2}.
\end{align*}
The formulation of the CR3BP admits an integral of motion, the Jacobi constant, defined as follows: 
\begin{equation}
\label{eq:jacobi}
    C_J(\mathbf{x}) = 2U(x,y,z) - (\dot{x}^2 + \dot{y}^2 + \dot{z}^2).
\end{equation}
For each of the seven orbital families, a subset of
periodic solutions is selected according to a prescribed
interval of orbital periods. Table~\ref{tab:orbit_families}
reports the nominal period $T_c$ and the corresponding
half-width $\Delta T$ of the selection interval for each
family. The resulting orbital environment includes
solutions with periods ranging from 6 to 27 days,
providing a broad spectrum of dynamical and geometrical
conditions under which the proposed OD framework is
assessed. The selected orbits are numerically propagated over one revolution of the synodic reference frame (approximately 28 days, corresponding to $2\pi$ nondimensional time units), with the resulting trajectories sampled at uniform time intervals of 5 minutes. The initial epochs of the trajectories in the synodic reference frame are independently drawn from a uniform distribution over $[0,2\pi]$. Numerical integration of the EOM is performed using a fifth-order implicit Runge--Kutta method of the Radau IIA family, as implemented in the SciPy library, with both absolute and relative tolerances set 
to \num{1e-9}.

\begin{table}[!t]
    \caption{Orbital families and period selection intervals}
    \label{tab:orbit_families}
    \centering
    \begin{tabular}{lccc}
        \hline
        Orbital family & $T_c$ & $\Delta T$ & Interval \\
                       & (days) & (days) & (days) \\
        \hline
        Halo $L_1$ North & 9  & 1 & [8,10] \\
        Halo $L_1$ South & 9  & 1 & [8,10] \\
        Halo $L_2$ North & 7  & 1 & [6,8] \\
        Halo $L_2$ South & 7  & 1 & [6,8] \\
        Lyapunov $L_1$   & 15 & 2 & [13,17] \\
        Lyapunov $L_2$   & 16 & 1 & [15,17] \\
        DRO             & 25 & 2 & [23,27] \\
        \hline
    \end{tabular}
\end{table}

While the motion of the target objects is modeled in the
synodic reference frame, the observation geometry is
described in an Earth-Centered Inertial (ECI) reference
frame, denoted by $O_{\mathrm{XYZ}}$. The transformation
between a nondimensional synodic state $\mathbf{x}$ and
the corresponding dimensional geocentric inertial state
$\mathbf{X}$ is given by
\begin{equation}
\label{eq_syn_to_eci}
    \mathbf{X} =
    \begin{bmatrix}
        \boldsymbol{\Omega}(t) & \mathbf{0}_{3\times3} \\
        \mathbf{0}_{3\times3} & \boldsymbol{\Omega}(t)
    \end{bmatrix}
    \left(
        \mathbf{L}\mathbf{x}
        + \mathbf{x}_{\mathrm{C}}
        - \mathbf{x}_{\mathrm{E}}
    \right).
\end{equation}
The dimensionalization matrix $\mathbf{L}$ is defined
in terms of the characteristic length and time units
($LU$ and $TU$, respectively):
\begin{equation}
    \mathbf{L} =
    LU\begin{bmatrix}
        \mathbf{I}_3 & \mathbf{0}_{3\times3} \\
        \mathbf{0}_{3\times3} & \dfrac{1}{TU}\mathbf{I}_3
    \end{bmatrix}.
\end{equation}
The vector $\mathbf{x}_{\mathrm{C}}$ accounts for the
transport velocity associated with the rotation of the
synodic reference frame, while $\mathbf{x}_{\mathrm{E}}$
accounts for the translation of the origin from the center of mass of the Earth--Moon system to the center of the Earth:
\begin{equation}
    \mathbf{x}_{\mathrm{C}}
    = LU
    \begin{bmatrix}
        \mathbf{0}_3 \\
        \boldsymbol{\omega}_s \times [x,y,z]^T
    \end{bmatrix}, \ \ 
    \mathbf{x}_{\mathrm{E}}
    = LU
    \begin{bmatrix}
        [-\mu,0,0]^T \\
        \boldsymbol{\omega}_s \times [-\mu,0,0]^T
    \end{bmatrix},
\end{equation}
where $\boldsymbol{\omega}_s=[0,0,\omega_s]^T$ is the
angular velocity vector of the synodic reference frame,
with $\omega_s=1/TU$.

The time-dependent rotation matrix
$\boldsymbol{\Omega}(t)\in\mathbb{R}^{3\times3}$
defines the orientation of the synodic reference frame
with respect to the ECI frame. Its initial orientation
is established from the osculating orbital elements
of the Moon obtained from the JPL Horizons ephemeris system\footnote{\url{https://ssd.jpl.nasa.gov/horizons/}} at a prescribed reference epoch $t_0$ set to 1 January 2027 at 00.00 TDB (midnight), corresponding to the Julian date $JD_0$. 
Under the assumption of circular motion of the primaries,
the subsequent rotation is described by
\begin{equation}
\label{eq:rotation_syn_eci}
    \boldsymbol{\Omega}(t) =
    \boldsymbol{\Omega}_3(\Omega_0)
    \boldsymbol{\Omega}_1(i_0)
    \boldsymbol{\Omega}_3(\omega_0+\nu_0+\omega_s t),
\end{equation}
where $\Omega_0$, $i_0$, $\omega_0$, and $\nu_0$ denote,
respectively, the right ascension of the ascending node,
the inclination, the argument of perigee, and the true
anomaly of the Moon at the reference epoch.

The elementary rotation matrices about the first and
third axes are defined as
\begin{equation}
    \boldsymbol{\Omega}_1(\alpha) =
    \begin{bmatrix}
        1 & 0 & 0 \\
        0 & c & -s \\
        0 & s & c
    \end{bmatrix}, \ \ 
    \boldsymbol{\Omega}_3(\alpha) =
    \begin{bmatrix}
        c & -s & 0 \\
        s & c & 0 \\
        0 & 0 & 1
    \end{bmatrix},
\end{equation}
with $c=\cos\alpha$ and $s=\sin\alpha$.

The dimensional time variable $t$ denotes the elapsed
time since the reference epoch $t_0$, while the
corresponding nondimensional time in the CR3BP is
$\tau=t/TU$. The reference quantities adopted throughout this work are summarized in Table~\ref{tab:od_constants}. The characteristic length and time units ($LU$ and $TU$), together with the mass parameter $\mu$, are adopted consistently with those used in the database of periodic solutions. An illustrative example of the observation scenario in the ECI reference frame is presented in Fig.~\ref{fig:orbits_geo}. 
The target trajectories are obtained by propagating the 
corresponding initial conditions in the synodic reference frame 
and subsequently transforming the resulting state components into the ECI frame. The trajectory of the Moon is also reported for reference.
\begin{figure}[!tbp]
	\centering \includegraphics[width=0.5\linewidth]{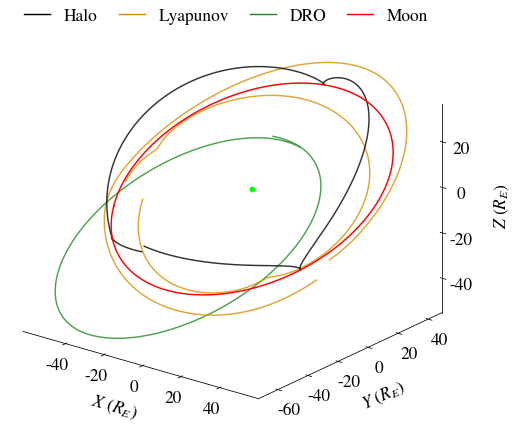}
	\caption{Representative target trajectories in the Earth-centered 
inertial reference frame, propagated over one revolution of the 
synodic frame.}
	\label{fig:orbits_geo}
\end{figure}

\begin{table}[!t]
    \caption{Reference quantities for the OD problem}
    \label{tab:od_constants}
    \centering
    \begin{tabular}{lrl}
        \hline
        Quantity & Value & Unit \\
        \hline
        $\mu$       & 0.0121505856    & -- \\
        $\mu_\mathrm{E}$       & 398600.4418    & $\mathrm{km}^3/\mathrm{s}^2$ \\
        $R_\mathrm{E}$ & 6378.1363 & km \\
        $R_\mathrm{M}$ & 1737.4 & km \\
        $LU$        & 389703.0   & km \\
        $TU$        & 382981.0   & s \\
        $JD_0$      & 2461406.5  & -- \\
        $\Omega_0$  & 352.990632 & deg \\
        $i_0$       & 27.638440  & deg \\
        $\omega_0$  & 90.065398  & deg \\
        $\nu_0$     & 120.582808 & deg \\
        \hline
    \end{tabular}
\end{table}
\subsection{Measurement Model}
Consider the OD problem depicted in Fig.~\ref{fig:od_1}.
The position vector of the observer in the geocentric inertial
reference frame $O_{XYZ}$ at epoch $t_i$ is denoted by
$\mathbf{R}_{o,i}$. An observation arc is defined by the
set of observables $\{\mathbf{y}_i\}_{i=1}^{N_{\mathrm{obs}}}, \ i=1,\ldots,N_{\mathrm{obs}}$:
\begin{equation*}
    \mathbf{y}_i =
    \begin{bmatrix}
        \theta_i, 
        \varphi_i
    \end{bmatrix}^T,
    \quad i=1,\ldots,N_{\mathrm{obs}}.
\end{equation*}
Let $\mathbf{X}_i$ denote the geocentric state of the target at observation epoch $t_i$, with position and
velocity components $\mathbf{R}_i$ and $\mathbf{V}_i$,
respectively:
\begin{equation*}
    \mathbf{X}_i =
    \begin{bmatrix}
        \mathbf{R}_i^T, 
        \mathbf{V}_i^T
    \end{bmatrix}^T,
    \quad i=1,\ldots,N_{\mathrm{obs}}.
\end{equation*}
The line-of-sight vector $\boldsymbol{\rho}_i$ is
defined as the difference between the position vectors
of the target and the observer, both expressed in the
geocentric inertial reference frame:
\begin{equation}
\label{eq:relvec}
    \boldsymbol{\rho}_i =
    \mathbf{R}_i-\mathbf{R}_{o,i}.
\end{equation}
The angular measures $\theta_i, \varphi_i$ describe the direction of
$\boldsymbol{\rho}_i$ in the local topocentric
reference frame centered at the observer. The measurement equations at epoch $t_i$ are indeed given by
\begin{align}
\label{eq:theta}
    \theta_i &=
    \operatorname{atan2}(Y_i,X_i)
    + \varepsilon_{\theta,i}, \\
\label{eq:phi}
    \varphi_i &=
    \arcsin\left(
        \frac{Z_i}{\|\boldsymbol{\rho}_i\|_2}
    \right)
    + \varepsilon_{\varphi,i}, 
\end{align} where
$(X_i,Y_i,Z_i)$ denote the components of the line-of-sight (LOS) vector expressed in the same frame.
Sensor-dependent measurement errors $\varepsilon_{\theta,i}$ and
$\varepsilon_{\varphi,i}$ are modeled as zero-mean Gaussian
random variables with standard deviations
$\sigma_\theta$ and $\sigma_\varphi$, respectively, of which the corresponding values are reported in
Table~\ref{tab:od_antenna}:
\begin{equation*}
    \varepsilon_{\theta,i}\sim
    \mathcal{N}(0,\sigma_\theta^2), \qquad
    \varepsilon_{\varphi,i}\sim
    \mathcal{N}(0,\sigma_\varphi^2).
\end{equation*}

\subsection{Observation Scenario}

A dataset of synthetic observation arcs is generated
from the 872 orbital solutions belonging to the seven
families introduced in the previous subsection.
For each orbital solution, 30 observation arcs are
constructed, each comprising $N_{\mathrm{obs}}=5$
angular observations. The initial observation epoch
and the observation cadence are varied to introduce
diversity in the observation geometry and temporal
distribution of the measurements. For each observation
arc, five independent measurement realizations are
generated by sampling from the noise distributions
defined in the previous subsection. This procedure
yields 150 synthetic measurement tracklets
per orbital solution.

Each measurement tracklet consists of a sequence of
observation epochs and corresponding angular measurements:
\begin{equation*}
    \{(t_i,\theta_i,\varphi_i)\}_{i=1}^{N_{\mathrm{obs}}},
\end{equation*}
obtained using the measurement model of Eqs. \eqref{eq:theta}--\eqref{eq:phi}. Each tracklet is
associated with the corresponding target state vector
$\mathbf{X}_{\mathrm{ref}}$ at the reference epoch
$t_{\mathrm{ref}}$, this last chosen chosen to coincide with the central observation, i.e., 
\begin{equation*}
    t_\mathrm{ref} = t_3.
\end{equation*}
The dataset initially comprises 130800 synthetic
measurement tracklets. To account for the visibility
constraints associated with ground-based observations,
only measurement tracklets for which all realized
elevation measurements are nonnegative are retained:
\begin{equation*}
    \varphi_i \geq 0, \quad i=1,\ldots,N_{\mathrm{obs}}.
\end{equation*}
The visibility criterion is applied independently to
each measurement realization. Following this filtering
procedure, the resulting dataset comprises 60682
measurement tracklets.
\subsection{Initialization by Quadratic Attributable and Admissible Region}
The performance of iterative OD algorithms, such as the NLSE method, is strongly dependent on the quality of the initial state estimate. The identification of suitable initial guesses therefore represents a fundamental step in the OD process, particularly when dealing with short arcs of angles-only observations in non-Keplerian dynamical environments. A conventional strategy to address this problem was investigated by Liu et al.~\cite{liu_initial_2024}, relying on the estimation of the attributable vector through quadratic regression and the subsequent definition of an admissible region in the range--range-rate space. The authors considered both family-specific admissible regions and a single consolidated admissible region encompassing the bounds of the different orbital families. The latter formulation is adopted in this work, avoiding the need for prior identification of the target orbital family or, alternatively, the separate exploration of multiple family-specific admissible regions. In the following, the combination of quadratic regression for the estimation of the attributable and the consolidated admissible region approach is referred to as the Quadratic Attributable and Admissible Region (QA-AR) method.

Given a short arc of angular observations, the attributable
vector at the reference epoch $t_{\mathrm{ref}}$ is defined as
\begin{equation}
    \mathbf{A}_{\mathrm{ref}} =
    [\theta_{\mathrm{ref}},\varphi_{\mathrm{ref}},
    \dot{\theta}_{\mathrm{ref}},
    \dot{\varphi}_{\mathrm{ref}}]^T.
\end{equation}
The components of the attributable are estimated by fitting
the angular observations with second-order polynomials in
time. Introducing the relative time variable
$\Delta t_i=t_i-t_{\mathrm{ref}}$, the angular measurements
are approximated as
\begin{align}
    \theta_i &\simeq a_0+a_1\Delta t_i+a_2\Delta t_i^2, \\
    \varphi_i &\simeq b_0+b_1\Delta t_i+b_2\Delta t_i^2,
\end{align}
where the polynomial coefficients are determined through
least-squares regression. The resulting estimate of the
attributable vector is therefore given by
\begin{equation}
\label{eq:liu_attr}
    \hat{\mathbf{A}}_{\mathrm{ref}}
    = [a_0,b_0,a_1,b_1]^T.
\end{equation}
The attributable provides an estimate of four of the six
quantities required to reconstruct the target state in
topocentric coordinates. The remaining unknowns are the range $\rho_{\mathrm{ref}}$ and the corresponding
range rate $\dot{\rho}_{\mathrm{ref}}$. Consequently, the
search for suitable initial state estimates is reduced
to a two-dimensional problem in the
$(\rho_{\mathrm{ref}},\dot{\rho}_{\mathrm{ref}})$ space, defining
a candidate target state at the reference epoch. 

Let $\mathbf{u}_{\mathrm{ref}}$ denote the line-of-sight unit
vector expressed in the local topocentric reference frame:
\begin{equation}
    \mathbf{u}_{\mathrm{ref}} =
    \begin{bmatrix}
        \cos\varphi_{\mathrm{ref}}\cos\theta_{\mathrm{ref}} \\
        \cos\varphi_{\mathrm{ref}}\sin\theta_{\mathrm{ref}} \\
        \sin\varphi_{\mathrm{ref}}
    \end{bmatrix}.
\end{equation}
The relative position and velocity of the target with
respect to the observer, expressed in the rotating
topocentric frame, are then given by
\begin{align}
    \boldsymbol{\rho}_{\mathrm{ref}}
    &= \rho_{\mathrm{ref}}\mathbf{u}_{\mathrm{ref}}, \\
    \dot{\boldsymbol{\rho}}_{\mathrm{ref}}
    &= \dot{\rho}_{\mathrm{ref}}\mathbf{u}_{\mathrm{ref}}
    + \rho_{\mathrm{ref}}\dot{\mathbf{u}}_{\mathrm{ref}},
\end{align}
where $\dot{\mathbf{u}}_{\mathrm{ref}}$ is obtained by 
differentiating the line-of-sight unit vector with respect 
to time:
\begin{equation}
    \dot{\mathbf{u}}_{\mathrm{ref}} =
    \begin{bmatrix}
        -\dot{\varphi}\sin\varphi\cos\theta
        -\dot{\theta}\cos\varphi\sin\theta \\
        -\dot{\varphi}\sin\varphi\sin\theta
        +\dot{\theta}\cos\varphi\cos\theta \\
        \dot{\varphi}\cos\varphi
    \end{bmatrix}_{t=t_{\mathrm{ref}}},
\end{equation}
with the angular coordinates and their time derivatives 
provided by Eq. \eqref{eq:liu_attr}. The 
corresponding geocentric state is recovered through the 
appropriate coordinate transformation. The admissible region approach introduces additional
constraints on the range--range-rate space by exploiting
prior knowledge of the dynamical environment in which
the target object is assumed to operate. In this work, the admissible region is constructed by imposing bounds on the range, range rate, Jacobi constant, and geocentric two-body specific energy of the target state at the reference epoch. The latter is defined as
\begin{equation}
    \mathcal{E}_\mathrm{E} = \frac{1}{2}\|\mathbf{V}_\mathrm{ref}\|^2 - \frac{\mu_\mathrm{E}}{\|\mathbf{R}_\mathrm{ref}\|},
\end{equation} where $\mu_\mathrm{E}$ denotes the gravitational parameter of the Earth. These bounds are
derived exclusively from the training subset of the orbital
dataset, whose construction is detailed in
Section~\ref{sec:generative_framework}. 
The resulting numerical bounds are reported in
Table~\ref{tab:admissible_bounds}.
\begin{table}[!t]
    \caption{Bounds defining the Admissible Region in the training dataset}
    \label{tab:admissible_bounds}
    \centering
    \begin{tabular}{lrrl}
        \hline
        Quantity & Lower bound & Upper bound & Unit \\
        \hline
        $\rho$      & 183958.82 & 598435.25 & km \\
        $\dot{\rho}$ & -0.96198 & 0.89663 & km/s \\
        $C_J$       & 2.68185 & 3.17003 & -- \\
        $\mathcal{E}_\mathrm{E}$ & -1.01262 & 2.85332
                         & km$^2$/s$^2$ \\
        \hline
    \end{tabular}
\end{table}Candidate states extracted from
this region are subsequently used as initial guesses
for the NLSE algorithm. Figure~\ref{fig:admissible_region} illustrates an example of 
the admissible region associated with a representative 
observation tracklet selected from the test subset. The same tracklet is used as a reference example throughout this work to illustrate the different stages of the proposed methodology. Although the constraints restrict the domain of admissible values of the range and range rate, a relatively large set of candidate states remains compatible with the prescribed orbital environment. The identification of suitable initial guesses within this region therefore remains a central aspect of the OD problem.
\begin{figure}[!tbp]
	\centering \includegraphics[width=0.6\linewidth]{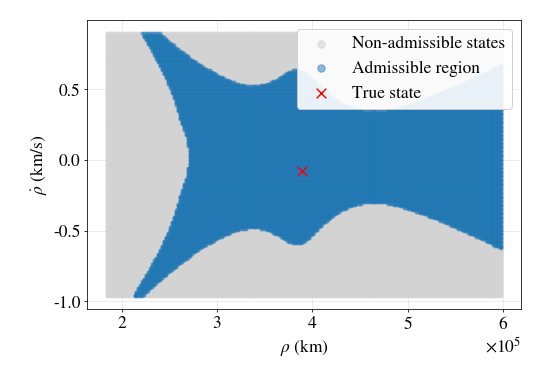}
	\caption{Example of an admissible region in the range--range-rate 
space associated with a representative test observation tracklet.}
	\label{fig:admissible_region}
\end{figure}
\subsection{Nonlinear Least-Squares Estimation}
A standard approach to state estimation in the cislunar
environment is Nonlinear Least-Squares Estimation (NLSE)
based on a Gauss--Newton iterative scheme. The method
minimizes the discrepancy between measured and predicted
observables over an observation arc, starting from an
initial estimate of the target state. Let
\begin{equation}
\label{eq:measurement_residual}
    \boldsymbol{\sigma}_i =
    \begin{bmatrix}
        \operatorname{atan2}(\sin\Delta\theta_i,
                             \cos\Delta\theta_i) \\
        \varphi_i-\hat{\varphi}_i
    \end{bmatrix},
\end{equation}
where $\Delta\theta_i=\theta_i-\hat{\theta}_i$.
The vector $\boldsymbol{\sigma}_i$ denotes the measurement
residual at observation epoch $t_i$, defined as the
difference between the measured observables
$(\theta_i,\varphi_i)$ and the predicted observables
$(\hat{\theta}_i,\hat{\varphi}_i)$. The azimuth residual
is expressed using the four-quadrant arctangent to
account for angular periodicity.

The predicted observables are obtained by transforming
the estimated geocentric state
$\hat{\mathbf{X}}_{\mathrm{ref}}$ at the reference epoch
$t_{\mathrm{ref}}$ into synodic coordinates by inverting Eq. \eqref{eq_syn_to_eci}. The EOM \eqref{eq:eom_CR3BP}
are then numerically integrated forward and backward
in time to recover the target states at the observation
epochs. Numerical propagation within the NLSE algorithm
is performed using a fourth-order Runge--Kutta (RK4)
integration scheme. The propagated states are subsequently
transformed back into the geocentric inertial reference
frame, and the predicted observables are evaluated using
the noiseless measurement model of Eqs. \eqref{eq:theta}--\eqref{eq:phi}.

Let $\boldsymbol{\sigma}\in\mathbb{R}^{2N_{\mathrm{obs}}}$
denote the global residual vector obtained by stacking
the individual measurement residuals:
\begin{equation*}
    \boldsymbol{\sigma} =
    [\boldsymbol{\sigma}_1^T,\ldots,
     \boldsymbol{\sigma}_{N_{\mathrm{obs}}}^T]^T.
\end{equation*}
For numerical conditioning, the geocentric state is
scaled using the characteristic length and velocity
units of the CR3BP:
\begin{equation}
    \mathbf{z} =
    \mathbf{L}^{-1}\hat{\mathbf{X}}_{\mathrm{ref}},
\end{equation}
where $\mathbf{L}$ is the dimensionalization matrix
introduced previously. The Gauss--Newton update at
iteration $j$ is then given by
\begin{equation}
\label{eq:newton}
    \mathbf{z}^{j+1} =
    \mathbf{z}^{j}
    -\lambda\mathbf{J}_j^\dagger
    \boldsymbol{\sigma}^{j},
\end{equation}
where $\lambda=1$ is the iteration step factor and
$\mathbf{J}_j$ denotes the Jacobian of the global
residual vector with respect to the scaled state:
\begin{equation}
    \mathbf{J}_j =
    \left.
    \frac{\partial\boldsymbol{\sigma}}
         {\partial\mathbf{z}}
    \right|_{\mathbf{z}=\mathbf{z}^{j}}
    \in\mathbb{R}^{2N_{\mathrm{obs}}\times6}.
\end{equation}
The Jacobian is evaluated through automatic
differentiation of the numerical propagation and
measurement models.

To mitigate the effects of poorly conditioned
directions in the estimation problem, the pseudoinverse
of the Jacobian is computed using a truncated Singular
Value Decomposition (SVD). Let
\begin{equation}
    \mathbf{J}_j =
    \mathbf{U}\mathbf{S}\mathbf{V}^T
\end{equation}
be the SVD of the Jacobian. Only singular values
greater than a prescribed fraction of the largest
singular value are retained. The truncated pseudoinverse
is constructed as
\begin{equation}
    \mathbf{J}_j^\dagger =
    \mathbf{V}\mathbf{S}^{\dagger}\mathbf{U}^T,
\end{equation}
where the diagonal elements of $\mathbf{S}^{\dagger}$
are given by
\begin{equation}
    S_{kk}^{\dagger} =
    \begin{cases}
        1/S_{kk}, & S_{kk} > \varepsilon_{\mathrm{SVD}}S_{11},\\
        0,        & \text{otherwise},
    \end{cases}
\end{equation}
with $\varepsilon_{\mathrm{SVD}}=\num{1e-4}$.

The quality of the state estimate at each iteration is
monitored through the mean squared normalized measurement
residual, defined as
\begin{equation}
\label{eq:chi2_mean}
    \overline{\chi^2}(\mathbf{z}) =
    \frac{1}{2N_{\mathrm{obs}}}
    \sum_{i=1}^{N_{\mathrm{obs}}}
    \left[
        \left(\frac{\sigma_{\theta,i}}{\sigma_\theta}\right)^2
        +
        \left(\frac{\sigma_{\varphi,i}}{\sigma_\varphi}\right)^2
    \right],
\end{equation}
where $\sigma_{\theta,i}$ and $\sigma_{\varphi,i}$ denote
the azimuth and elevation components of the residual
vector $\boldsymbol{\sigma}_i$, respectively.

An iteration is accepted only if it does not increase
the objective function, i.e.,
\begin{equation}
    \overline{\chi^2}(\mathbf{z}^{j+1})
    \leq
    \overline{\chi^2}(\mathbf{z}^{j}).
\end{equation}
The iterative procedure is terminated when either the
norm of the state correction falls below a prescribed
threshold,
\begin{equation}
\label{eq:convergence_state}
    \|\mathbf{z}^{j+1}-\mathbf{z}^{j}\|_2
    < \varepsilon_x,
\end{equation}
or the relative improvement in the objective function
becomes sufficiently small:
\begin{equation}
\label{eq:convergence_cost}
    \frac{
        \overline{\chi^2}(\mathbf{z}^{j})
        -\overline{\chi^2}(\mathbf{z}^{j+1})
    }{
        \max(\overline{\chi^2}(\mathbf{z}^{j}),10^{-15})
    }
    < \varepsilon_J.
\end{equation}
The convergence tolerances are set to
$\varepsilon_x=10^{-9}$ and $\varepsilon_J=10^{-8}$,
with a maximum number of iterations
$N_{\max}=100$. The procedure is also terminated if
the proposed correction increases the objective
function or if numerical failures are encountered.

It is worth mentioning that the numerical convergence
criteria are independent of the magnitude of the final
measurement residual. A small state correction or
objective improvement may also indicate stagnation
of the iterative procedure, particularly in the presence
of poorly observable state components. Consequently,
the statistical consistency of the refined solution
with the measurement uncertainties is assessed separately
from the numerical convergence of the algorithm.

\section{GENERATIVE FRAMEWORK}
\label{sec:generative_framework}
Although the Orbit Determination problem is traditionally
formulated as an inverse problem, it can alternatively be
interpreted as a conditional density estimation problem
within the framework of generative modeling. This perspective allows the uncertainty
associated with the estimation problem to be represented
through a probability distribution over the target state,
rather than through a single deterministic estimate.

More specifically, the target state
$\bar{\mathbf{X}}_{\mathrm{ref},k}$ at the reference epoch
is regarded as a realization of an unknown probability
distribution conditioned on the available observations:
\begin{equation}
\label{eq:cond_OD}
    \bar{\mathbf{X}}_{\mathrm{ref},k}
    \sim p(\mathbf{X}_{\mathrm{ref}}|\mathbf{Y}_k).
\end{equation}
where $\mathbf{Y}_k$ denotes a vector representation of
the information associated with the observed tracklet.

This section presents the generative formulation of the
OD problem, introducing first the representation adopted
for the conditioning observations and the target states,
followed by the architecture and training strategy of
the generative model, and finally the inference procedure. 
\subsection{Orbit Determination Dataset}
\label{sec:dataset_partitioning}
A natural formulation of Eq. \eqref{eq:cond_OD} consists in estimating the
distribution of the target state, expressed in geocentric
inertial coordinates, directly conditioned on the
sequence of angular measurements. Such a representation,
however, presents several challenges from a generative
modeling perspective. Besides the heterogeneous scales
of the physical quantities involved and the relatively
high dimensionality of the conditioning vector, the
Cartesian representation does not explicitly account
for the geometrical structure of the angles-only OD
problem, in which different components of the target
state are characterized by substantially different
degrees of observability.

Alternative representations of the same estimation
problem can therefore facilitate the learning of the
underlying conditional probability distribution.
In the present work, the geometry of the observation
problem is exploited to construct both a compact
representation of the measurement tracklet and a
parametrization of the target state relative to the
estimated line-of-sight geometry.
\subsubsection{Conditioning Representation}

Rather than directly conditioning the generative model
on the sequence of angular measurements, the information
associated with the observation tracklet is represented
through a polynomial approximation of the temporal
evolution of the line-of-sight unit vector. This
representation avoids the discontinuities associated
with the angular parametrization while providing a
compact description of the observed motion of the target.

For each observation epoch $t_i$, the measured angular
observables are used to reconstruct the corresponding
line-of-sight unit vector $\mathbf{u}_i$ in the topocentric East--North--Up (ENU) reference frame. Introducing the dimensionless
relative time
\begin{equation*}
    \tau_i = \frac{\Delta t_i}{T_s},
\end{equation*}
where $T_s=60$~s is a characteristic time introduced
for numerical scaling, a quadratic polynomial is
independently fitted to each Cartesian component of
the line-of-sight unit vector:
\begin{equation}
\label{eq:los_quadratic}
    \tilde{\mathbf{u}}(\tau) =
    \mathbf{a}\tau^2+\mathbf{b}\tau+\mathbf{c},
\end{equation}
where $\mathbf{a},\mathbf{b},\mathbf{c}\in\mathbb{R}^3$
denote the dimensionless polynomial coefficient vectors
obtained through least-squares regression.

Since the polynomial approximation does not explicitly
preserve the unit norm of the line-of-sight vector,
the estimated direction at the reference epoch is
obtained by normalizing the polynomial evaluated at
$\tau=0$:
\begin{equation}
\label{eq:u_hat}
    \hat{\mathbf{u}} =
    \frac{\mathbf{c}}{\|\mathbf{c}\|}.
\end{equation}
The corresponding time derivative is obtained by
differentiating the normalized polynomial with respect
to physical time:
\begin{equation}
\label{eq:udot_hat}
    \hat{\dot{\mathbf{u}}} =
    \frac{1}{T_s\|\mathbf{c}\|}
    \left(\mathbf{I}_3-
    \hat{\mathbf{u}}\hat{\mathbf{u}}^T\right)
    \mathbf{b}.
\end{equation}
This formulation ensures that the estimated
line-of-sight direction has a unit norm and that its
time derivative belongs to the corresponding tangent
plane, that is,
$\hat{\mathbf{u}}^T\hat{\dot{\mathbf{u}}}=0$.

In addition to the polynomial coefficients, the
conditioning vector incorporates the absolute reference
epoch $t_{\mathrm{ref}}$ and the geocentric inertial
position of the observer $\mathbf{R}_{o,\mathrm{ref}}$,
thereby retaining the information associated with the
absolute observation geometry.

The resulting conditioning vector is defined as
%
\begin{equation}
\label{eq:conditioning_vector}
    \mathbf{Y}_k =
    \begin{bmatrix}
        t_{\mathrm{ref}} &
        \mathbf{R}_{o,\mathrm{ref}}^T &
        \mathbf{a}^T &
        \mathbf{b}^T &
        \mathbf{c}^T
    \end{bmatrix}_k^T
    \in\mathbb{R}^{13}.
\end{equation}
This representation provides a fixed-dimensional
description of the observation tracklet, independent
of the number of angular measurements employed in the
polynomial regression.
\subsubsection{Target State Representation}

The geometry of the angles-only OD problem naturally
suggests an alternative parametrization of the target
state. At the reference epoch, the geocentric position
and velocity of the target can be expressed as
\begin{align}
\label{eq:relative_position}
    \mathbf{R}_{\mathrm{ref}} &=
    \mathbf{R}_{o,\mathrm{ref}}+\rho\mathbf{u}_{I}, \\
\label{eq:relative_velocity}
    \mathbf{V}_{\mathrm{ref}} &=
    \mathbf{V}_{o,\mathrm{ref}}
    +\dot{\rho}\mathbf{u}_{I}
    +\rho\dot{\mathbf{u}}_{I},
\end{align} where $\mathbf{u}_I$ denotes the representation of the line-of-sight unit vector in the ECI reference frame, such that $\boldsymbol{\rho}_{\mathrm{ref}}=\rho\mathbf{u}_I$.
The observer velocity is obtained
by assuming a rigid-body rotation of the Earth at
a constant angular velocity:
\begin{equation}
    \mathbf{V}_{o,\mathrm{ref}} =
    \boldsymbol{\omega}_{E}\times
    \mathbf{R}_{o,\mathrm{ref}},
\end{equation}
where $\boldsymbol{\omega}_{E}=\omega_E[0,0,1]^T$
denotes the angular velocity vector of the Earth,
assuming its rotation axis to be aligned with the
$z$-axis of the geocentric inertial reference frame.

The quadratic approximation introduced in Eq. \eqref{eq:los_quadratic} provides estimates of the
line-of-sight direction and its time derivative at
the reference epoch, while the range and range rate are not directly observable. However, these estimates are affected by both measurement noise and approximation errors arising from the polynomial regression. Restricting the estimation problem to the range and range rate would therefore confine the candidate states to a two-dimensional subset of the state space that, in general, does not contain the true target state.

Rather than learning the geocentric Cartesian state
directly, the generative model is developed
to estimate the range and range rate, together with
corrections to the line-of-sight quantities inferred
from the quadratic approximation Eq. \eqref{eq:los_quadratic}. These corrections
are defined intrinsically on the unit sphere
$\mathbb{S}^2$ and expressed in a local tangent-space
representation. By explicitly embedding the geometry
of the observation problem into the target state
parametrization, this formulation alleviates the
learning burden on the generative model, which is no
longer required to independently infer geometrical
relationships that can be established analytically.
This is particularly relevant in the context of
cislunar OD, given the high sensitivity of the
subsequent nonlinear estimation procedure to the
accuracy of the initial state estimate.

Let $\mathbf{u},\hat{\mathbf{u}}\in\mathbb{S}^2$
denote the true and estimated line-of-sight directions,
respectively, expressed in ENU. The tangent plane associated with the estimated
direction is defined as
\begin{equation}
    T_{\hat{\mathbf{u}}}\mathbb{S}^2 =
    \left\{\mathbf{v}\in\mathbb{R}^3:
    \hat{\mathbf{u}}^T\mathbf{v}=0\right\}.
\end{equation}
Let $\mathbf{B}=[\mathbf{e}_1,\mathbf{e}_2]
\in\mathbb{R}^{3\times2}$ denote an orthonormal basis
of this tangent plane, satisfying
\begin{equation}
    \mathbf{B}^T\mathbf{B}=\mathbf{I}_2,
    \qquad
    \mathbf{B}^T\hat{\mathbf{u}}=\mathbf{0}_2.
\end{equation}
Both the direction and derivative corrections are
represented with respect to this common tangent basis.
The correction associated with the LOS direction is defined through the logarithmic map
on the unit sphere, which maps the true direction
$\mathbf{u}$ onto the tangent plane associated with
the estimated direction $\hat{\mathbf{u}}$:
\begin{equation}
    \operatorname{Log}_{\hat{\mathbf{u}}}(\mathbf{u})
    \in T_{\hat{\mathbf{u}}}\mathbb{S}^2.
\end{equation}
Let $\gamma$ denote the angular separation between
the true and estimated line-of-sight directions:
\begin{equation}
    \gamma =
    \arccos(\hat{\mathbf{u}}^T\mathbf{u}).
\end{equation}
The logarithmic map is then expressed as
\begin{equation}
\label{eq:los_logmap}
    \operatorname{Log}_{\hat{\mathbf{u}}}(\mathbf{u})
    =
    \frac{\gamma}{\sin\gamma}
    \left(\mathbf{u}-
    \cos\gamma\,\hat{\mathbf{u}}\right),
\end{equation}
with its continuous extension at $\gamma=0$. \\ The two-dimensional correction associated with the
estimated line-of-sight direction is obtained by
projecting the resulting tangent vector onto the
local orthonormal basis:
\begin{equation}
\label{eq:xi_correction}
    \boldsymbol{\xi} =
    \mathbf{B}^T
    \operatorname{Log}_{\hat{\mathbf{u}}}(\mathbf{u})
    \in\mathbb{R}^2.
\end{equation}
The Euclidean norm  of $\boldsymbol{\xi}$ corresponds to
the angular separation between the true and estimated line-of-sight directions.

The definition of the correction associated with the
LOS derivative requires additional care,
since the true and estimated derivatives belong
to different tangent spaces, $T_{\mathbf{u}}\mathbb{S}^2$ and
$T_{\hat{\mathbf{u}}}\mathbb{S}^2$, respectively.
To compare these quantities within a common tangent
space, the true line-of-sight derivative is parallel
transported along the shortest geodesic connecting
$\mathbf{u}$ and $\hat{\mathbf{u}}$. Denoting the
parallel transport operator by
$\mathcal{P}_{\mathbf{u}\rightarrow\hat{\mathbf{u}}}$,
the transported derivative is given by
\begin{equation}
\label{eq:parallel_transport}
\begin{split}
    \mathcal{P}_{\mathbf{u}\rightarrow\hat{\mathbf{u}}}
    (\dot{\mathbf{u}})
    ={}& \dot{\mathbf{u}} -\frac{\dot{\mathbf{u}}^T\hat{\mathbf{u}}}
    {1+\mathbf{u}^T\hat{\mathbf{u}}}
    (\mathbf{u}+\hat{\mathbf{u}}).
\end{split}
\end{equation}
The derivative correction is then defined as the
difference between the transported true derivative
and the estimated derivative, projected onto the
local tangent basis:
\begin{equation}
\label{eq:eta_correction}
    \boldsymbol{\eta} =
    \mathbf{B}^T
    \left[
    \mathcal{P}_{\mathbf{u}\rightarrow\hat{\mathbf{u}}}
    (\dot{\mathbf{u}})
    -\hat{\dot{\mathbf{u}}}
    \right]
    \in\mathbb{R}^2.
\end{equation}
The components of $\boldsymbol{\eta}$ represent the correction
to the estimated angular motion of the target.
The resulting target state representation is finally defined as
\begin{equation}
\label{eq:generative_target}
    \mathbf{s}_k =
    \begin{bmatrix}
        \rho, 
        \dot{\rho}, 
        \boldsymbol{\xi}^T, 
        \boldsymbol{\eta}^T
    \end{bmatrix}^T_k
    \in\mathbb{R}^{6}.
\end{equation}

The parametrization in Eq. \eqref{eq:generative_target} preserves the dimensionality
of the original estimation problem while explicitly
accounting for the different degrees of observability
of the target state components. In particular, the
generative model is required to learn the distribution
of the range and range rate, together with local
corrections to the line-of-sight quantities already
inferred from the angular measurements.

The conditional density estimation problem introduced
in Eq. \eqref{eq:cond_OD} is consequently reformulated
in terms of the geometry-informed target representation:
\begin{equation}
\label{eq:conditional_target}
    \mathbf{s}_k\sim p(\mathbf{s}|\mathbf{Y}_k).
\end{equation}
Given a realization of the target vector $\mathbf{s}_k$,
the corresponding line-of-sight direction is recovered
through the exponential map on the unit sphere:
%
\begin{equation}
\label{eq:los_expmap}
    \mathbf{u}
    = \operatorname{Exp}_{\hat{\mathbf{u}}}
    (\mathbf{B}\boldsymbol{\xi})
    = \cos(\|\boldsymbol{\xi}\|)
    \hat{\mathbf{u}}
    +\frac{\sin(\|\boldsymbol{\xi}\|)}
    {\|\boldsymbol{\xi}\|}
    \mathbf{B}\boldsymbol{\xi},
\end{equation}
with its continuous extension at
$\|\boldsymbol{\xi}\|=0$.

The corresponding LOS derivative is obtained
by applying the derivative correction in the reference
tangent plane and subsequently parallel transporting
the corrected derivative to the tangent plane
associated with the recovered direction:
\begin{equation}
\label{eq:udot_reconstruction}
    \dot{\mathbf{u}} =
    \mathcal{P}_{\hat{\mathbf{u}}\rightarrow\mathbf{u}}
    \left(
        \hat{\dot{\mathbf{u}}}
        +\mathbf{B}\boldsymbol{\eta}
    \right).
\end{equation}
The reconstructed line-of-sight quantities are then
transformed from the topocentric ENU reference frame
to the geocentric inertial reference frame, accounting
for the rotational motion of the observer. The target
Cartesian state is finally recovered through
Eqs. \eqref{eq:relative_position} and
\eqref{eq:relative_velocity}.

The proposed parametrization therefore establishes
a local correspondence between the geometry-informed
representation and the geocentric Cartesian state,
which can be expressed as
\begin{equation}
\label{eq:state_reconstruction}
    \mathbf{X}_{\mathrm{ref},k}
    =\mathcal{T}(\mathbf{s}_k;\mathbf{Y}_k),
\end{equation}
where $\mathcal{T}$ denotes the analytical state
reconstruction operator.
\subsubsection{Dataset Partitioning and Normalization}
A primary objective of the present work is to assess
the generalization capabilities of the generative
model to orbital solutions not encountered during
training. From an operational perspective, the
underlying idea is to train a generative model on
a variety of observation scenarios associated with
known, mission-relevant orbital solutions, and to
subsequently employ the model to generate initial
state estimates upon acquisition of a new observation
tracklet, potentially originating from a target
operating in a previously unexplored region of the
phase space.

To reproduce this scenario, the partitioning into
training, validation, and test datasets is performed
at the level of the orbital solutions, rather than
at the level of the individual measurement tracklets.
Within each orbital family, the solutions are ordered
according to their Jacobi constant, which also
constitutes one of the dynamical quantities employed
in the construction of the admissible region for the
QAAR approach.

The orbital solutions are partitioned according to
a nominal 70/15/15 training, validation, and test
ratio. More specifically, the training subset is
constructed from the central portion of the Jacobi
constant interval associated with each orbital family.
The validation and test subsets are assigned to
progressively more distant intervals on either side
of the training domain, as illustrated in
Fig.~\ref{fig:jacobi_partitioning}.

\begin{figure}[!tbp]
    \centering
    \includegraphics[width = 0.6\linewidth]{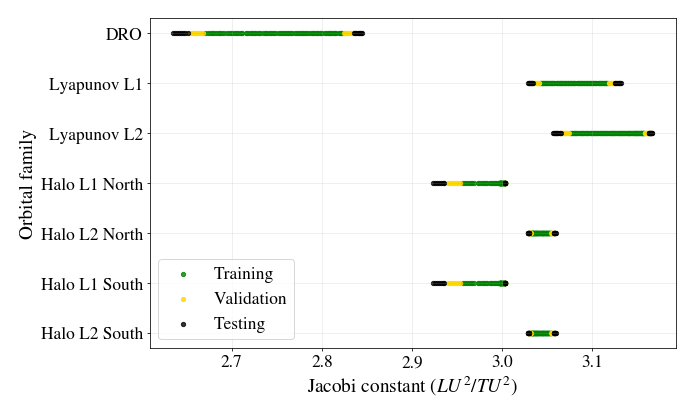}
    \caption{Partitioning of the orbital solutions within
each orbital family according to their Jacobi constant.
The central interval is assigned to the training
subset, while progressively more distant intervals
are assigned to the validation and test subsets.}
    \label{fig:jacobi_partitioning}
\end{figure}

This partitioning strategy is intended to assess the
capability of the generative model to extrapolate
beyond the range of Jacobi constants encountered
during training, while retaining the same underlying
orbital families. The resulting partitioning of the
orbital solutions is illustrated in
Fig.~\ref{fig:orbit_partitioning}.
\begin{figure}[!tbp]
    \centering
    \includegraphics[width = 0.5\linewidth]{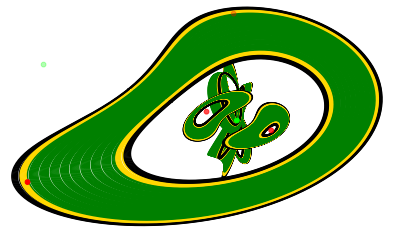}
    \caption{Distribution of the orbital solutions assigned
to the training, validation, and test subsets in the
Earth--Moon synodic reference frame.}
    \label{fig:orbit_partitioning}
\end{figure}
All measurement tracklets associated with a given
orbital solution, including the different observation
geometries and measurement noise realizations, are
assigned exclusively to the corresponding subset.
This prevents information leakage between the training,
validation, and test datasets through observations
of the same underlying orbital solution.

Particular care is devoted to the selection of the
nominal orbital periods and corresponding selection
intervals to obtain a reasonably balanced representation
of the different orbital families. The resulting
distribution of orbital solutions across the three
subsets is reported in
Table~\ref{tab:orbit_partitioning}. 
\begin{table}[!t]
\caption{Partitioning of the Orbital Solutions}
\label{tab:orbit_partitioning}
\centering
\begin{tabular}{lrrrr}
\hline
Orbital family & Total & Train & Val. & Test \\
\hline
Halo $L_1$ North     & 103 & 75  & 14 & 14 \\
Halo $L_1$ South     & 103 & 75  & 14 & 14 \\
Halo $L_2$ North     & 132 & 96  & 18 & 18 \\
Halo $L_2$ South     & 132 & 96  & 18 & 18 \\
Lyapunov $L_1$       & 127 & 91  & 18 & 18 \\
Lyapunov $L_2$       & 159 & 115 & 22 & 22 \\
DRO                  & 116 & 84  & 16 & 16 \\
\hline
Total                & 872 & 632 & 120 & 120 \\
\hline
\end{tabular}
\end{table}
Following the generation and visibility filtering of
the synthetic measurement tracklets, as described in
the Observation Scenario subsection, the resulting
training, validation, and test datasets comprise
43904, 8315, and 8463 samples, respectively. Each subset consists of paired conditioning and
target vectors $(\mathbf{Y}_k,\mathbf{s}_k)$,
constructed according to the representations
introduced in the previous subsections. The training subset is also employed to derive the
bounds defining the admissible region of the QAAR
approach, as reported in
Table~\ref{tab:admissible_bounds}, thereby ensuring
that both initialization methodologies exploit prior
information originating from the same subset of
orbital solutions.

Prior to training, both the conditioning and target
vectors undergo a two-stage normalization procedure.
First, a physics-based scaling is applied to the
individual components. The observer position and range are scaled by the characteristic length
unit of the CR3BP, while the range rate is scaled by
the corresponding characteristic velocity unit $LU/TU$.
Additional scaling factors are applied to the
polynomial coefficients and the line-of-sight
derivative corrections to reduce the differences in
magnitude among the individual components.

The resulting conditioning and target vectors are
subsequently standardized component-wise to zero mean
and unit variance. The statistical moments employed
in this transformation are computed exclusively from
the training dataset and consistently applied to the
validation and test datasets, thereby preventing
information leakage between the subsets.
\subsection{Conditional Normalizing Flow Models}

Normalizing flow models provide a tractable representation
of the conditional probability density $p(\mathbf{s}|\mathbf{Y})$
through a sequence of differentiable and invertible
transformations \cite{dinh2015nice,papamakarios2019}.
Let $\mathbf{w}\in\mathbb{R}^{6}$ denote a random variable
with a known and tractable probability density function
$p(\mathbf{w})$, and let
$f:\mathbb{R}^{6}\rightarrow\mathbb{R}^{6}$ denote an
invertible mapping conditioned on the observations:
\begin{equation}
\label{eq:flow}
    \mathbf{w}=f(\mathbf{s}_k|\mathbf{Y}_k),
\end{equation}
whose inverse transformation is given by
\begin{equation}
\label{eq:inverse}
    \mathbf{s}_k =
    f^{-1}(\mathbf{w}|\mathbf{Y}_k)
    =g(\mathbf{w}|\mathbf{Y}_k).
\end{equation}
By the change-of-variables formula, the conditional
log-likelihood of each data sample can be expressed as
\begin{equation}
\label{eq:logvar}
    \log p(\mathbf{s}_k|\mathbf{Y}_k)
    =\log p(\mathbf{w})
    +\log|\det\mathbf{J}_f|,
\end{equation}
where $\mathbf{J}_f\in\mathbb{R}^{6\times6}$ denotes
the Jacobian of the transformation with respect to
the target vector for fixed conditioning $\mathbf{Y}_k$.
Both the target and conditioning vectors are intended
in their standardized representation.

In the present work, a Neural Spline Flow (NSF) architecture is implemented using the \texttt{glasflow}\footnote{Michael J. Williams, jmcginn, federicostak, and John Veitch, uofgravity/glasflow: v0.5.0. (Nov. 02, 2026). Zenodo. doi: \url{10.5281/zenodo.23897084.}} library \cite{nflows}. The model consists of a composition
of $n_a$ invertible transformation blocks, followed
by an additional invertible linear transformation:
\begin{equation}
\label{eq:flow_composition}
    f=\ell_{n_a+1}\circ f_{n_a}\circ\ldots\circ f_1.
\end{equation}
Each block consists of a fixed random permutation
$\pi_j$, a learnable invertible linear transformation
$\ell_j$, parametrised through an LU decomposition,
and a conditional rational-quadratic spline coupling
transformation $c_j$:
\begin{equation}
\label{eq:flow_block}
    f_j=c_j\circ\ell_j\circ\pi_j.
\end{equation}
Within each coupling layer, the input vector
$\mathbf{q}_j\in\mathbb{R}^{6}$ is partitioned into
two complementary subsets, $\mathbf{q}_{j,A}$ and
$\mathbf{q}_{j,B}$, according to an alternating
binary mask. The former remains unchanged and,
together with the conditioning vector $\mathbf{Y}_k$,
parametrizes the transformation applied to the latter:
\begin{align}
    \tilde{\mathbf{q}}_{j,A}&=\mathbf{q}_{j,A},\\
    \tilde{\mathbf{q}}_{j,B}&=
    \mathcal{S}_j(\mathbf{q}_{j,B};\boldsymbol{\psi}_j),
\end{align}
where $\mathcal{S}_j$ denotes an element-wise monotonic
rational-quadratic spline transformation. Each spline
is defined over the interval $[-B_s,B_s]$, partitioned
into $n_b$ bins, and extended using linear tails outside
this domain. The corresponding parameters, comprising
the bin widths, heights, and internal knot derivatives,
are obtained from a residual neural network $h_j$:
\begin{equation}
    \boldsymbol{\psi}_j =
    h_j(\mathbf{q}_{j,A},\mathbf{Y}_k).
\end{equation}
Each network comprises $n_r$ residual blocks with
hidden dimension $d_h$ and ReLU activation functions.
The conditioning vector $\mathbf{Y}_k$ is directly
provided to the residual networks, without employing
a separate encoding architecture.

The coupling structure, together with the
LU-parametrized linear transformations, ensures
a tractable evaluation of the Jacobian determinant.
The overall conditional log-likelihood is therefore
obtained by summing the contributions of the individual
transformations:
%
\begin{equation}
\label{eq:flow_loss_k}
    \log p(\mathbf{s}_k|\mathbf{Y}_k)
    =\log p(\mathbf{w})
    +\sum_{j=1}^{n_a}\log|\det\mathbf{J}_{c_j}|+\sum_{j=1}^{n_a+1}\log|\det\mathbf{J}_{\ell_j}|.
\end{equation}
The base distribution is chosen as a standard
multivariate normal distribution,
$\mathbf{w}\sim\mathcal{N}(\mathbf{0}_6,\mathbf{I}_6)$,
whose log-density is given by
\begin{equation}
    \log p(\mathbf{w})=
    -\frac{1}{2}\mathbf{w}^{T}\mathbf{w}
    -3\log(2\pi).
\end{equation}
Since the expected value $\mathbb{E}[\mathbf{w}^{T}\mathbf{w}]=6$,
the expected log-density under the prescribed base
distribution is
\begin{equation}
\label{eq:expected_base_logdensity}
    \mathbb{E}_{\mathbf{w}\sim p}
    [\log p(\mathbf{w})]
    =-3\left(1+\log(2\pi)\right)
    \simeq -8.514.
\end{equation}
This value provides a reference for assessing the
agreement between the distribution of the encoded
training samples and the prescribed base distribution.
\subsection{Generative Orbit Determination}

Once the conditional normalizing flow has been trained,
the OD problem is addressed by sampling from the learned
conditional probability distribution of the target state. Given a new observation tracklet, represented by the
conditioning vector $\mathbf{Y}_{\mathrm{new}}$,
a set of $N_s$ independent samples is drawn from the
standard multivariate normal base distribution:
\begin{equation}
    \mathbf{w}^{(m)}
    \sim\mathcal{N}(\mathbf{0}_6,\mathbf{I}_6),
    \qquad m=1,\ldots,N_s.
\end{equation}
The sampled latent variables are subsequently mapped
through the inverse flow conditioned on the available
observations:
\begin{equation}
\label{eq:generative_od}
    \hat{\mathbf{s}}^{(m)}
    = g(\mathbf{w}^{(m)}|\mathbf{Y}_{\mathrm{new}}).
\end{equation}
Following the inversion of the normalization procedure,
the corresponding geocentric Cartesian states are
reconstructed through the transformation introduced
in Eq. \eqref{eq:state_reconstruction}:
\begin{equation}
    \hat{\mathbf{X}}_{\mathrm{ref}}^{(m)}
    =\mathcal{T}
    (\hat{\mathbf{s}}^{(m)};\mathbf{Y}_{\mathrm{new}}),
    \qquad m=1,\ldots,N_s.
\end{equation}
The resulting ensemble of candidate states represents
a Monte Carlo approximation of the learned conditional
distribution of the target state at the reference epoch. A key advantage of this approach lies in its ability
to generate multiple state hypotheses for the same
observation tracklet, thereby accounting for the
ambiguity inherent in the angles-only OD problem.
Unlike deterministic regression approaches, the
generative formulation allows for the representation
of non-Gaussian and potentially multimodal conditional
distributions.

The proposed methodology follows the conventional OD
strategy of identifying suitable initial state estimates
for subsequent refinement through a nonlinear estimation
algorithm. However, rather than explicitly constructing
and exploring an admissible region in the range--range-rate
space, as in the QA-AR approach, the generative model
directly provides candidate states by sampling from the
learned conditional distribution in the six-dimensional
state space. Each generated candidate state is propagated according
to the equations of motion, and its consistency with
the observed tracklet is assessed through the mean
squared normalized measurement residual introduced
in Eq. \eqref{eq:chi2_mean}. To reduce the computational cost associated with the
evaluation of the generated ensemble, a two-stage
screening procedure is adopted. The measurement residuals
are initially evaluated for all $N_s$ candidate states
using a relatively coarse numerical integration.
The $N_q$ candidates yielding the smallest residuals
are subsequently retained and re-evaluated using a
finer integration scheme. Let $\mathcal{I}_q$ denote the set of indices of the
retained candidates. Two strategies are investigated
for the selection of the initial state estimate
within this subset.
\paragraph{Minimum-Residual Initialization}

The first strategy (referred as FLOW-R) selects the candidate state
minimizing the discrepancy between the measured
and predicted observables:
\begin{equation}
\label{eq:min_residual_selection}
    m_{\mathrm{res}} =
    \underset{m\in\mathcal{I}_q}{\arg\min}
    \;
    \overline{\chi^2}
    (\hat{\mathbf{X}}_{\mathrm{ref}}^{(m)}).
\end{equation}
This approach follows the conventional criterion
of identifying an initial state estimate based
exclusively on its consistency with the available
measurements.
\paragraph{Hybrid Density-Based Initialization}

Given the limited observability characterizing
the angles-only OD problem, a smaller measurement
residual does not necessarily correspond to a more
accurate estimate of the target state. In particular,
the exclusive minimization of the measurement
residual may favor candidate states that reproduce
the measurement noise at the expense of accuracy
in poorly observable components of the state.

The probabilistic formulation adopted in this work
provides an additional criterion for discriminating
between candidate states that exhibit satisfactory
agreement with the observations, and referred as FLOW-H. Rather than
exclusively minimizing the measurement residual,
the second strategy selects the candidate associated
with the highest learned conditional probability
density among those satisfying a prescribed
measurement residual threshold. Let $\mathcal{I}_{\chi}$ denote the subset of
retained candidates satisfying
\begin{equation}
\label{eq:density_eligible}
    \mathcal{I}_{\chi} =
    \left\{
    m\in\mathcal{I}_q:
    \overline{\chi^2}
    (\hat{\mathbf{X}}_{\mathrm{ref}}^{(m)})
    < \chi_{\mathrm{th}}
    \right\},
\end{equation}
where $\chi_{\mathrm{th}}=1$ is adopted in the
present work, corresponding to a root-mean-square
normalized measurement residual below unity.

If this subset is non-empty, the selected candidate
is the one maximizing the conditional log-likelihood
evaluated through the normalizing flow. Otherwise,
the minimum-residual criterion is adopted. The
resulting hybrid selection strategy is therefore
defined as
\begin{equation}
\label{eq:hybrid_selection}
    m_{\mathrm{hyb}} =
    \begin{cases}
        \displaystyle
        \underset{m\in\mathcal{I}_{\chi}}{\arg\max}
        \;
        \log p_f
        (\hat{\mathbf{s}}^{(m)}|
        \mathbf{Y}_{\mathrm{new}}),
        & \mathcal{I}_{\chi}\neq\varnothing,
        \\[2ex]
        m_{\mathrm{res}},
        & \mathcal{I}_{\chi}=\varnothing.
    \end{cases}
\end{equation}
This hybrid criterion exploits the information encoded
in the learned conditional probability distribution
to favor statistically plausible state estimates,
once satisfactory consistency with the measurements
has been established. In the absence of candidates
satisfying the prescribed residual threshold, the
strategy naturally reverts to minimum-residual
initialization. For both initialization strategies, the selected
Cartesian state is subsequently employed to initialize
the NLSE algorithm introduced in the previous section.
The proposed framework therefore combines the
probabilistic representation capabilities of generative
models with the measurement-based refinement of
conventional OD methods.
\section{RESULTS}
\label{sec:results}
In this Section the model configurations are presented together with the experimental results. Attention is devoted to establishing a fair comparison between the
proposed methodology and the QA-AR approach, both in terms
of the accuracy of the initial state estimates and the
resulting performance of the NLSE algorithm.
\subsection{Model Configuration and Training Dynamics}
The conditional normalizing flow architecture introduced
in the previous section is implemented using $n_a=2$
invertible transformation blocks. The residual networks
parameterizing the spline transformations comprise
$n_r=2$ residual blocks with hidden dimension $d_h=64$.
The rational-quadratic spline transformations are defined
using $n_b=8$ bins over the interval $[-B_s,B_s]$,
with $B_s=4$. The resulting architecture is relatively
lightweight, allowing for efficient training over 200 epochs. 

The model is trained by minimizing the negative
conditional log-likelihood defined in Eq. \eqref{eq:logvar},
averaged over the training samples:
\begin{equation}
\label{eq:flow_loss}
    \mathcal{L}_{\mathrm{flow}} =
    -\frac{1}{n_{\mathrm{train}}}
    \sum_{k=1}^{n_{\mathrm{train}}}
    \log p_f(\mathbf{s}_k|\mathbf{Y}_k).
\end{equation}
The Adam optimizer is used with
a learning rate of $10^{-4}$ and a batch size of 256.
Gradient clipping is applied with a maximum gradient
norm of 10 to promote numerical stability during
optimization. An early stopping criterion based on
the validation loss is adopted, with a patience of
10 epochs and a minimum improvement of $10^{-5}$.
Owing to the limited complexity of the architecture,
the computational cost of training is relatively low,
with an average computational time of approximately
2.4~s per epoch.
Figure~\ref{fig:training_dynamics} illustrates the
evolution of the loss function throughout training,
together with the individual contributions associated
with the base log-density and the Jacobian
log-determinant. Dashed and solid lines denote the
training and validation curves, respectively.
\begin{figure}[!tbp]
    \centering
    \includegraphics[width = 0.6\linewidth]{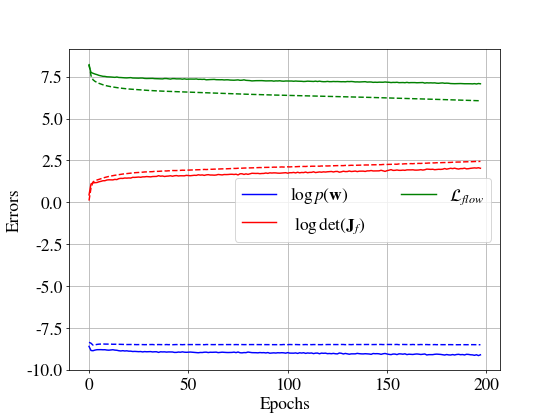}
    \caption{Training dynamics of the conditional normalizing flow. The evolution of the negative conditional log-likelihood is reported together with the individual contributions of the base log-density and the Jacobian log-determinant. Dashed and solid lines denote training and validation losses, respectively.}
    \label{fig:training_dynamics}
\end{figure}

The discrepancy between the training and validation
curves indicates a moderate generalization gap, which
should also be interpreted in light of the extrapolative
partitioning strategy adopted in this work. As shown in
the following subsections, this discrepancy does not
preclude the generation of accurate initial state
estimates for previously unseen orbital solutions.

Preliminary numerical experiments with more expressive
architectures, comprising a larger number of invertible
transformation blocks, yielded lower training losses
at convergence, albeit at the expense of a substantially
larger generalization gap. The relatively compact
architecture adopted in this work therefore represents
a compromise between the expressiveness of the generative
model and its ability to generalize beyond the orbital
solutions encountered during training.
\subsection{Calibration of the Learned Conditional Distribution}

The maximization of the conditional log-likelihood
in Eq. \eqref{eq:logvar} aims to identify an invertible
transformation between the prescribed Gaussian base
distribution and the underlying conditional distribution
of the target state. The training dynamics reported
in Fig.~\ref{fig:training_dynamics} suggest that the
distribution of the encoded latent samples agrees,
in terms of the expected log-density, with the
prescribed Gaussian distribution, as quantified in
Eq. \eqref{eq:expected_base_logdensity}. Specifically,
the mean latent log-density evaluated on the training
and validation datasets is $-8.500$ and $-9.102$,
respectively, against the theoretical value of $-8.514$.

This quantity, however, provides only an aggregate
measure of the agreement between the two distributions.
A more comprehensive assessment of the calibration
of the latent distribution is therefore conducted.

Figure~\ref{fig:calibration_latent} reports the marginal
distributions of the latent variables obtained by
encoding the training samples. The empirical distributions
exhibit good agreement with the prescribed standard
normal distribution, with negligible deviations of the
empirical means from zero. Slight departures from the
reference distribution are observed along the second
and sixth latent dimensions, particularly in terms
of their dispersion.
\begin{figure*}[!tbp]
    \centering
    \includegraphics[width=0.9\linewidth]{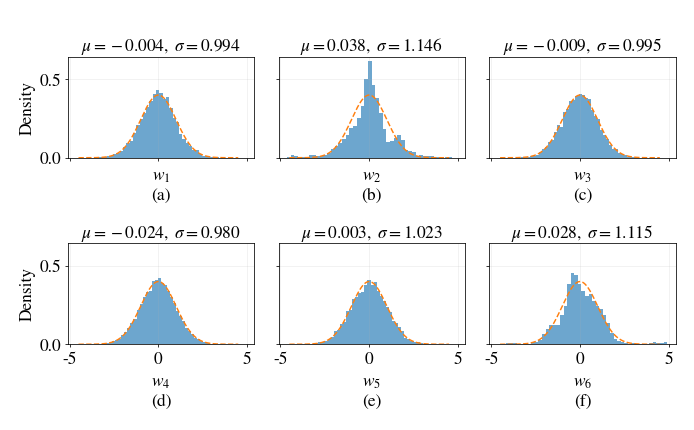}
    \caption{Marginal distributions of the latent variables obtained by encoding the training dataset. The empirical histograms are compared with the reference standard normal distribution (dashed line). The empirical mean $\mu$ and standard deviation $\sigma$ are reported for each latent dimension.}
    \label{fig:calibration_latent}
\end{figure*}

The analysis is complemented by an assessment of the
radial probability coverage of the latent distribution.
Since the prescribed base distribution consists of six
independent standard normal random variables, the
squared Euclidean norm of the latent vector follows
a chi-squared distribution with six degrees of freedom:
\begin{equation}
\label{eq:latent_chi2}
    R^2 = \mathbf{w}^{T}\mathbf{w}
    = \sum_{j=1}^{6} w_j^2
    \sim \chi_6^2.
\end{equation}
For a given nominal probability $\alpha\in(0,1)$,
a hypersphere of radius
$\sqrt{F_{\chi_6^2}^{-1}(\alpha)}$ centered at the
origin contains a probability mass equal to $\alpha$
under the prescribed Gaussian distribution, where
$F_{\chi_6^2}^{-1}$ denotes the inverse cumulative
distribution function of the chi-squared distribution.

The empirical coverage of the encoded samples is
therefore evaluated as
\begin{equation}
\label{eq:latent_coverage}
    \widehat{C}(\alpha) =
    \frac{1}{N}
    \sum_{k=1}^{N}
    \mathbb{I}\left[
    \mathbf{w}_k^{T}\mathbf{w}_k
    \leq F_{\chi_6^2}^{-1}(\alpha)
    \right],
\end{equation}
where $\mathbb{I}[\cdot]$ denotes the indicator function
and $N$ is the number of samples in the considered
dataset. Perfect radial calibration corresponds to
$\widehat{C}(\alpha)=\alpha$.

The resulting calibration curves for the training
and test datasets are reported in
Fig.~\ref{fig:calibration_coverage}. Both curves
exhibit close agreement with the nominal probability
coverage. A slight departure from perfect calibration
is observed for the test dataset at higher nominal
probabilities, indicating an underrepresentation of
the uncertainty in the tails of the learned
distribution.
\begin{figure}[!tbp]
    \centering
    \includegraphics[width=0.5\linewidth]{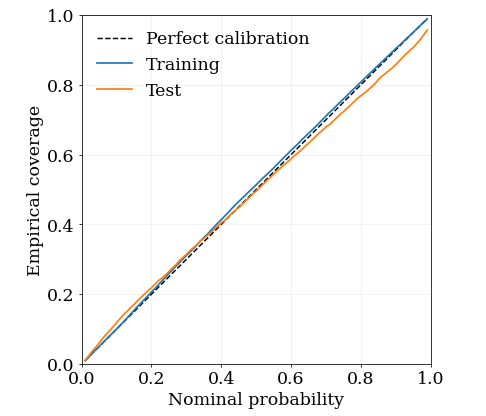}
    \caption{Radial calibration of the learned conditional
distribution on the training and test datasets. The dashed diagonal denotes perfect radial calibration.}
    \label{fig:calibration_coverage}
\end{figure}

These results are particularly encouraging given the
extrapolative partitioning strategy adopted in this
work, suggesting that the model retains satisfactory
calibration when conditioned on observations associated
with previously unseen orbital solutions. The observed agreement with the prescribed base
distribution supports the use of Gaussian latent
sampling to generate statistically representative
ensembles of candidate states in the physical space.
This property enables applications beyond the
generation of initial state estimates, including
uncertainty quantification and nonlinear uncertainty
propagation, as further discussed in
Section~\ref{sec:discussion}.
\subsection{Initial State Estimation}
\label{sec:initial_state_estimation}

The capability of the generative model to provide
accurate initial state estimates is first assessed
independently of the subsequent NLSE refinement.
For each observation tracklet, $N_s=100$ candidate
states are generated from the learned conditional
distribution, of which $N_q=20$ are retained for
the accurate evaluation of the measurement residual,
following the two-stage screening procedure described
in the previous section. The two selection strategies presented above are investigated: Both operate on the same ensemble of generated samples, thereby isolating the effect of the selection criterion.

Figure~\ref{fig:selection_example} illustrates the differences between the two candidate-selection strategies for the observation tracklet previously considered in Fig.~\ref{fig:admissible_region}. For this illustrative example, 1000 samples are generated and represented in the range--range-rate plane and in the tangent-coordinate spaces associated with the LOS direction and its time derivative. Notably, 98.7\% of the generated samples satisfy the dynamical admissibility constraints adopted in the QA-AR approach, despite these constraints not being explicitly imposed during generation.

\begin{figure*}[!tbp]
    \centering
    \includegraphics[width=\linewidth]{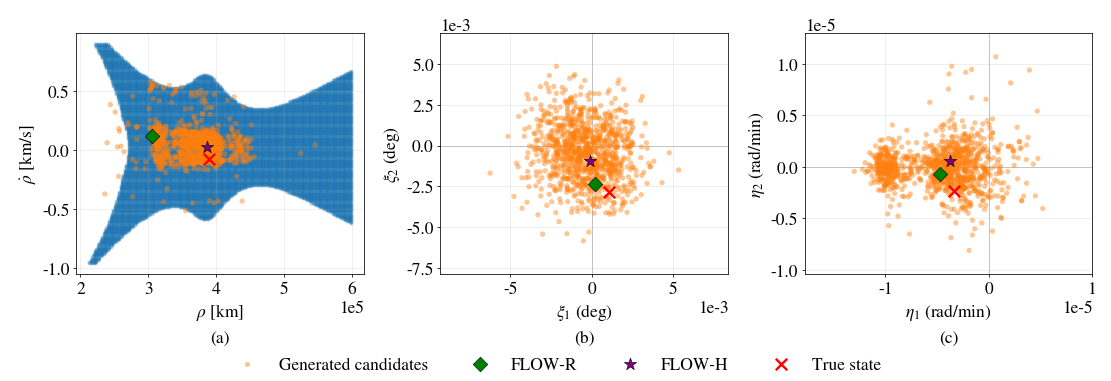}
    \caption{Illustration of the two flow-based
initialization strategies for an individual
observation tracklet. The results in range--range-rate space (a) also depict the admissible region of Fig. \ref{fig:admissible_region}.}
    \label{fig:selection_example}
\end{figure*}

The example illustrates how the exclusive
minimization of the measurement residual may favor
candidate states located in regions of relatively
low conditional probability density. Conversely,
FLOW-H exploits the probabilistic information
encoded in the learned conditional distribution
to select a more plausible initial state estimate,
while maintaining consistency with the observations
within the prescribed measurement residual threshold.
The analysis is subsequently extended to the entire
test dataset, comprising 8463 observation tracklets (with 100 candidates).
The two flow-based initialization strategies are
compared with the conventional QA-AR approach, for
which candidate states are obtained by discretizing
the range--range-rate domain over a $100\times100$
grid and retaining the dynamically admissible
solutions. For the FLOW-H strategy, conditional density
maximization is successfully employed in 6759
cases (79.87\%), while the minimum-residual
fallback is activated for the remaining 1704
tracklets (20.13\%). Valid initial state estimates
are obtained for all test tracklets.

Figure~\ref{fig:initialization_comparison} reports
the empirical distributions of the measurement
residual and the position and velocity estimation
errors for the three initialization strategies.
\begin{figure*}[!tbp]
    \centering
    \includegraphics[width=\linewidth]{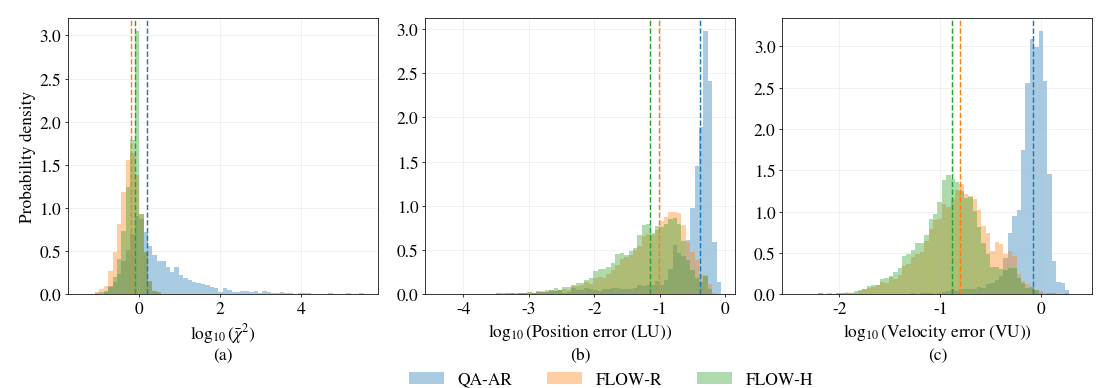}
    \caption{Empirical distributions of the normalized
measurement residual (a), position error (b),
and velocity error (c) of the initial state
estimates obtained through QA-AR, FLOW-R and FLOW-H
over the 8463 test tracklets. The distributions are
represented in logarithmic coordinates, with the
dashed vertical lines denoting the corresponding
median values.}
    \label{fig:initialization_comparison}
\end{figure*}
Both flow-based initialization strategies provide
a substantial improvement over the QA-AR approach
in terms of measurement consistency and state
estimation accuracy. In particular, the distributions
of the position and velocity errors are shifted
toward substantially lower values, with FLOW-H
achieving a reduction in the median position and
velocity errors of approximately 83\% and 85\%,
respectively, compared with QA-AR.

The comparison between FLOW-R and FLOW-H further
demonstrates the benefits of exploiting the
conditional probability density in the selection
of the initial state estimate. Although FLOW-H
results in a slightly larger median measurement
residual, the median position and velocity errors
are reduced by approximately 25\% and 16\%,
respectively. The improvement is also observed
at the higher percentiles of the error distributions,
indicating that the hybrid selection criterion
mitigates the occurrence of large initialization
errors.

These results highlight a fundamental limitation
of residual-based selection in angles-only OD:
closer agreement with the available measurements
does not necessarily correspond to a more accurate
estimate of the target state. The learned conditional
distribution provides complementary statistical
information that can be exploited to discriminate
between candidate states exhibiting comparable
measurement consistency. On the basis of these results, the FLOW-H strategy
is retained for the subsequent assessment of the
NLSE algorithm.
\subsection{Orbit Determination Performance}
The initial state estimates obtained through the QA-AR
and FLOW-H strategies are subsequently refined using
the NLSE algorithm. An additional reference case
(EXACT) is considered, in which the algorithm is
initialized at the true target state. Since the
estimation procedure minimizes the discrepancy with
the noisy observations, rather than the error with
respect to the true state, a departure from the
exact solution is expected even in this latter case. The same configuration of the NLSE algorithm is
adopted for the three initialization strategies,
with a maximum number of 100 iterations, a tolerance
on the state correction of $10^{-9}$, and a unit
step size. A single integration step between
successive observation epochs is employed, as
preliminary numerical experiments with finer
integration schemes showed no appreciable differences
in the estimation results, at the expense of an
increased computational cost.

Figure~\ref{fig:od_performance} summarizes the performance
of the NLSE algorithm for the three initialization
strategies over the complete test dataset. The statistical
properties of the normalized measurement residual, the
position error, and the velocity error are reported in
panels (a), (b), and (c), respectively, both before and
after NLSE refinement.

\begin{figure*}[!tbp]
    \centering
    \includegraphics[width=\textwidth]{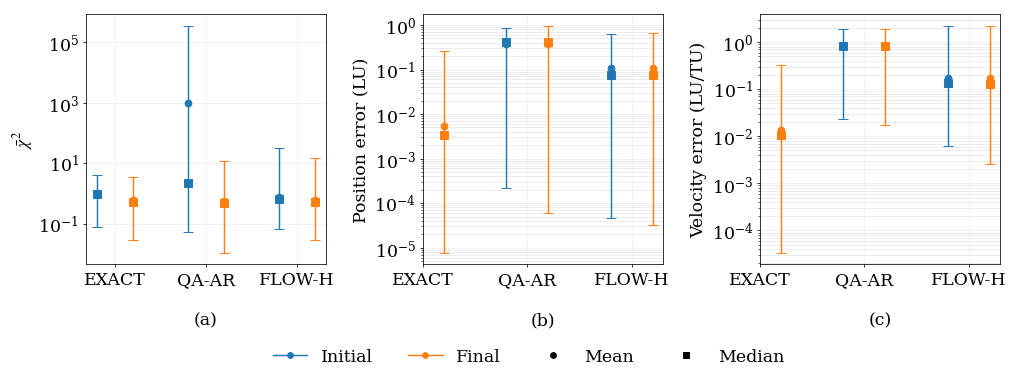}
    \caption{Statistical comparison of the initial and
    final estimates for the three initialization strategies:
    (a) normalized measurement residual, (b) position
    error, and (c) velocity error. Blue and orange markers
    denote the initial estimates and the estimates
    obtained upon termination of the NLSE algorithm,
    respectively. Circular and square markers indicate
    the mean and median values, while the vertical bars
    extend between the minimum and maximum values.}
    \label{fig:od_performance}
\end{figure*}

In terms of convergence behavior, the FLOW-H
initialization exhibits a remarkable similarity
to the EXACT case. The numerical convergence rates
are 57.91\%, 64.21\%, and 58.01\% for EXACT, QA-AR,
and FLOW-H, respectively, with a corresponding
average number of iterations of 2.99, 3.16, and 2.98. As shown in Fig.~\ref{fig:od_performance}(a), comparable
measurement residuals are obtained upon termination
of the NLSE algorithm for all three initialization
strategies. However, the results reported in
Figs.~\ref{fig:od_performance}(b) and (c) indicate
that, under the adopted NLSE formulation, the accuracy
of the final state estimates remains strongly dependent
on the initialization. In particular, FLOW-H yields
substantially lower mean and median position and
velocity errors than QA-AR, with the improvement
achieved through the generative initialization being
largely preserved following nonlinear refinement. These results highlight the importance of incorporating
additional statistical information into the angles-only
OD problem, where substantially different state
estimates may reproduce the available measurements
with comparable accuracy.

\section{DISCUSSION}
The numerical results presented in the previous section highlight the benefits of addressing the angles-only IOD problem through conditional generative modeling. The fundamental difference between the proposed formulation and conventional admissible region methodologies can be appreciated from Fig.~\ref{fig:selection_example}. While the QA-AR approach identifies a domain of dynamically admissible states, the generative model provides a probabilistic characterization of the state space conditioned on the available observations. In the illustrative example, the generated samples are predominantly concentrated within a subregion of the admissible domain in the vicinity of the true solution. Consequently, rather than systematically exploring the entire admissible region, the generative model allocates samples according to their learned conditional probability distribution, exploiting statistical knowledge of the orbital environment acquired during training.

A further distinction concerns the parametrization of the inverse problem. While the QA-AR formulation restricts the generation of initial state estimates to the range--range-rate space associated with a prescribed attributable, the proposed geometrical representation retains the uncertainty associated with the estimation of the LOS direction and its time derivative. This allows the conditional distribution to capture statistical dependencies between all six components of the target state. The generative formulation therefore provides not only a more informative exploration of the state space, but also a more comprehensive representation of the uncertainty associated with the observations. The comparison between FLOW-R and FLOW-H further highlights the relevance of learning the conditional probability density itself, rather than exclusively learning a mapping from observations to state estimates. The improved state estimation accuracy achieved by FLOW-H demonstrates that the statistical information encoded within the learned distribution can complement the information provided by the measurement residuals. This is particularly relevant in weakly observable and potentially non-unique estimation problems, where minimizing the measurement residual alone may not lead to the most accurate state estimate. 

Beyond the identification of suitable initial state estimates, the availability of a generative representation of the conditional distribution opens further perspectives for statistical orbit determination. Two exploratory investigations are presented in the remainder of this section. First, the dynamical consistency of the generated state hypotheses is qualitatively assessed through their nonlinear propagation. Subsequently, the potential of the learned conditional distribution to support sequential OD is investigated through its integration into a preliminary particle-based estimation scheme.
\label{sec:discussion}
\subsection{Dynamical Interpretation}
Consider again the distribution of generated candidates presented in Fig.~\ref{fig:selection_example}. The same observation tracklet is used in Fig.~\ref{fig:trajectory_propagation} to illustrate the evolution of the corresponding trajectories over half a synodic period. The figure also reports the reference trajectory and the orbit obtained following NLSE, initialized from the candidate selected according to the FLOW-H criterion. For clarity, only the 50 highest-ranked generated candidates are displayed, together with the selected initialization and its refined solution.
\begin{figure}[!tbp]
    \centering
    \includegraphics[width=0.6\linewidth]{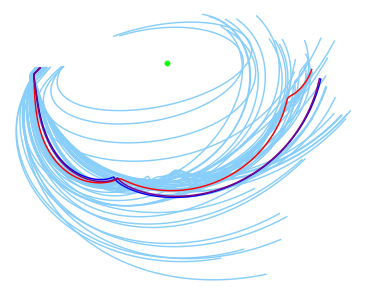}
    \caption{Propagation over half a synodic period of 50 generated initial conditions selected according to the FLOW-H criterion. The selected ensemble is shown in light blue, the true trajectory in red, the FLOW-H initialization in purple, NLSE-refined trajectory in blue. All trajectories are represented in the ECI frame. }
    \label{fig:trajectory_propagation}
\end{figure}
In this illustrative example, the propagated candidates form a relatively concentrated bundle of trajectories in the vicinity of the reference orbit, suggesting that the conditional normalizing flow captures not only plausible initial states but also coherent structures in the associated dynamical evolution. Furthermore, most of the propagated trajectories appear to exhibit the characteristic geometry of the orbital family to which the target belongs, with the discrepancies with respect to the true trajectory being predominantly associated with differences in orbital phase. This behavior is further illustrated in Fig.~\ref{fig:trajectory_components}, where the Cartesian components of the propagated trajectories are compared with the reference and refined solutions. The figure additionally shows the ensemble mean and a band corresponding to one standard deviation of the selected trajectories at each propagation epoch.
\begin{figure*}[!tbp]
    \centering
    \includegraphics[width=\textwidth]{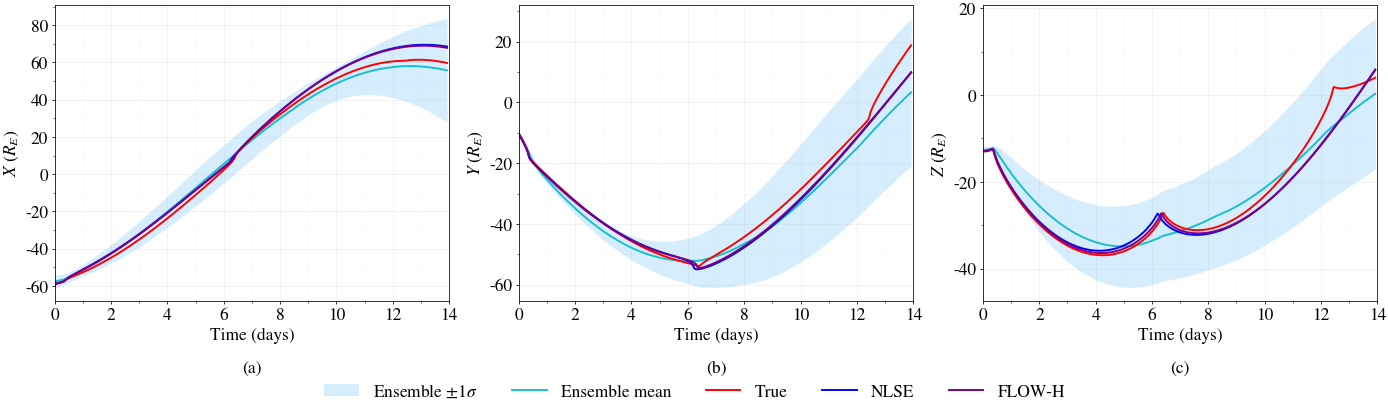}
    \caption{Time evolution of the Cartesian position components of the propagated trajectories shown in Fig.~\ref{fig:trajectory_propagation}. The shaded regions represent the ensemble mean $\pm 1\sigma$, computed from the 50 selected generated trajectories at each epoch. The true trajectory, FLOW-H initialization, and NLSE-refined solution are shown for comparison.}
    \label{fig:trajectory_components}
\end{figure*}
These visualizations are intended to provide a qualitative illustration of the dynamical structure represented by the learned conditional distribution, rather than a statistical assessment of long-term trajectory uncertainty. In particular, the displayed trajectories constitute a selected subset of the generated samples, and their dispersion should not be interpreted as a calibrated confidence or credible region. A systematic assessment of the robustness of trajectory reconstruction and candidate selection would require further analysis across multiple observation geometries and independent realizations of the generated distribution. Nevertheless, the principal contribution of the proposed approach lies in its probabilistic formulation of the angles-only initial orbit determination problem. Rather than assuming that a unique and accurate Cartesian state can be recovered from a tracklet comprising only five angular observations, the conditional flow provides a representation of the range of plausible initial conditions associated with the available measurements. Together with the calibration analysis and the quantitative evaluation of the initialization and refinement strategies, the present example illustrates the potential of this probabilistic representation for subsequent uncertainty propagation.
\subsection{Toward Sequential Generative Orbit Determination}
\label{sec:sequential}
The availability of a generative representation of the
conditional distribution of the target state suggests
further applications beyond the initialization of
conventional OD algorithms. In particular, it is of
interest to investigate whether the proposed framework
can be naturally extended to a sequential OD scenario,
in which information from previously acquired tracklets
is exploited in the estimation of the target state. To illustrate this possibility, the target trajectory
previously considered in Fig.~\ref{fig:selection_example_tracklet}
is observed over five consecutive tracklets, with
reference epochs separated by approximately 2.5 hours.
\begin{figure}[!tbp]
    \centering
    \includegraphics[width=0.6\linewidth]{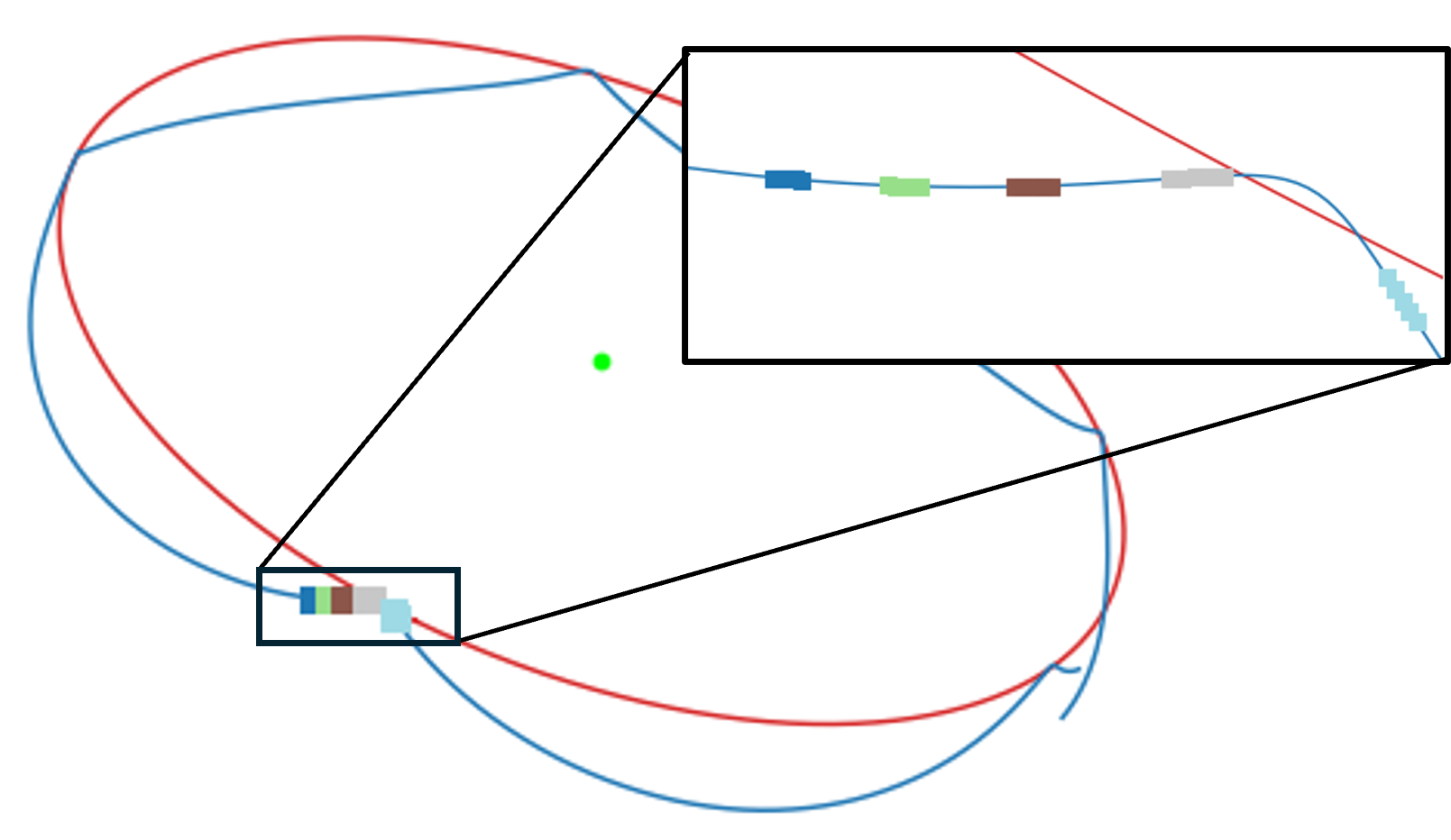}
    \caption{Observation scenario in the ECI reference frame, showing the target trajectory (blue) and the Moon's orbit (red). The magnified view highlights the five
successive observation tracklets, identified by
different colors.}
    \label{fig:selection_example_tracklet}
\end{figure}
Figure~\ref{fig:sequential_distributions} reports the
evolution of the position components in the ECI reference
frame, together with the independently generated
conditional ensembles. For each tracklet, up to 20
candidates selected according to the FLOW-H criterion
are propagated to the following reference epoch.
\begin{figure*}[!tbp]
    \centering
    \includegraphics[width=\linewidth]{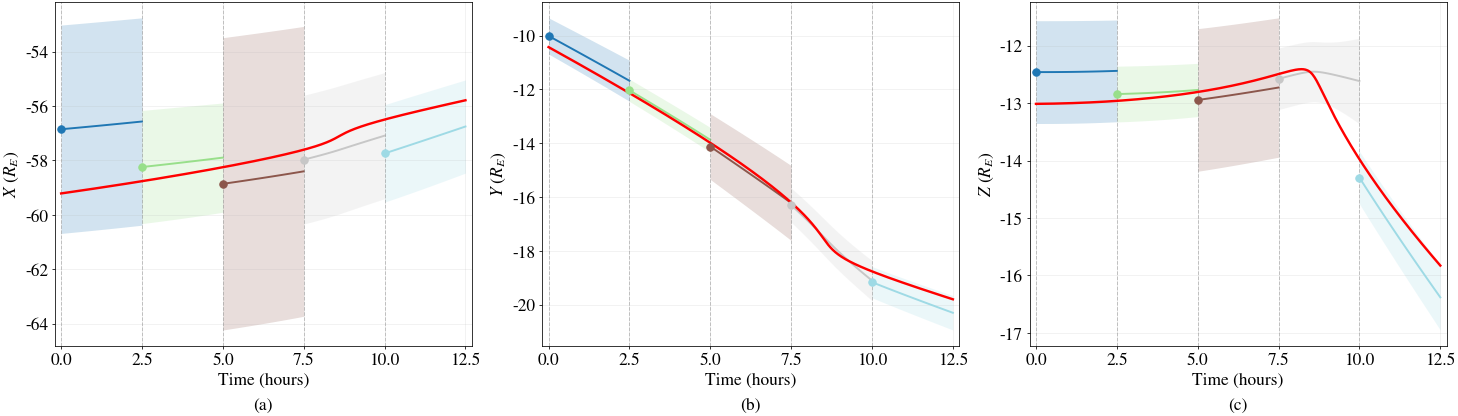}
    \caption{Evolution of the ECI position components of
the independently generated FLOW-H ensembles over five
consecutive observation tracklets. Solid lines and
shaded regions denote the ensemble mean and the
corresponding one-standard-deviation intervals,
respectively. Vertical dashed lines indicate the
reference epochs, while the red line denotes the
true trajectory.}
    \label{fig:sequential_distributions}
\end{figure*}
The resulting distributions exhibit good agreement with
the true trajectory, with a deterioration in the
estimation accuracy observed between 7.5 and 10 hours,
in correspondence with a close lunar passage.

In a sequential estimation scenario, the selection of
newly generated candidates can additionally account for
their dynamical compatibility with the estimates obtained
from previous observations. To explore this possibility,
a preliminary particle-based estimation scheme is
implemented. At each reference epoch, the previously
generated particles are propagated according to the
CR3BP dynamics, and the resulting ensemble is augmented
with newly generated candidates satisfying prescribed
measurement consistency and state proximity criteria.
The particles are subsequently reweighted according
to the measurement likelihood. When excessive weight
degeneracy is detected, the observation update is
discarded and the predicted ensemble is retained.

The resulting sequential estimates are illustrated in
Fig.~\ref{fig:sequential_estimation}, together with
the independently generated FLOW-H trajectories.
\begin{figure*}[!tbp]
    \centering
    \includegraphics[width=\linewidth]{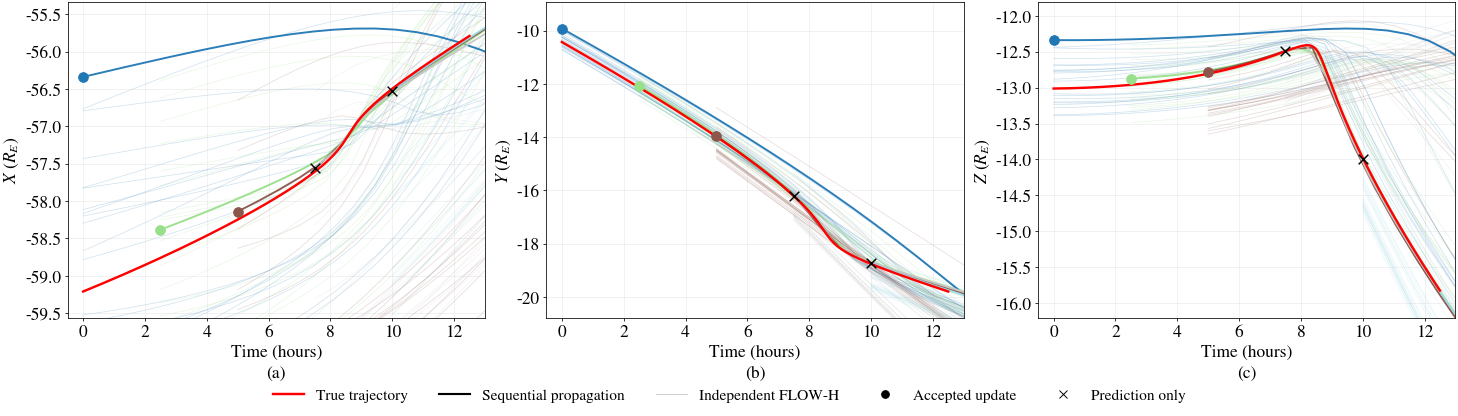}
    \caption{Sequential estimation of the target trajectory
in the ECI reference frame. The sequential estimates
are compared with the independently generated FLOW-H
trajectories and the true trajectory (red). Circular
and cross markers indicate reference epochs at which
the observation update is accepted or the predicted
estimate is retained, respectively.}
    \label{fig:sequential_estimation}
\end{figure*}
The progressive assimilation of the observations
allows for the identification of a trajectory in
close agreement with the true one. Interestingly,
although the observation updates associated with the
last two tracklets are rejected due to particle weight
degeneracy, the propagation of the previously obtained
estimate remains close to the target trajectory.

The dynamical consistency of the resulting estimates
is further investigated by propagating the independently
generated and sequentially obtained solutions over a
period of seven days, as reported in
Fig.~\ref{fig:sequential_propagation}. 
\begin{figure*}[!tbp]
    \centering
    \includegraphics[width=\linewidth]{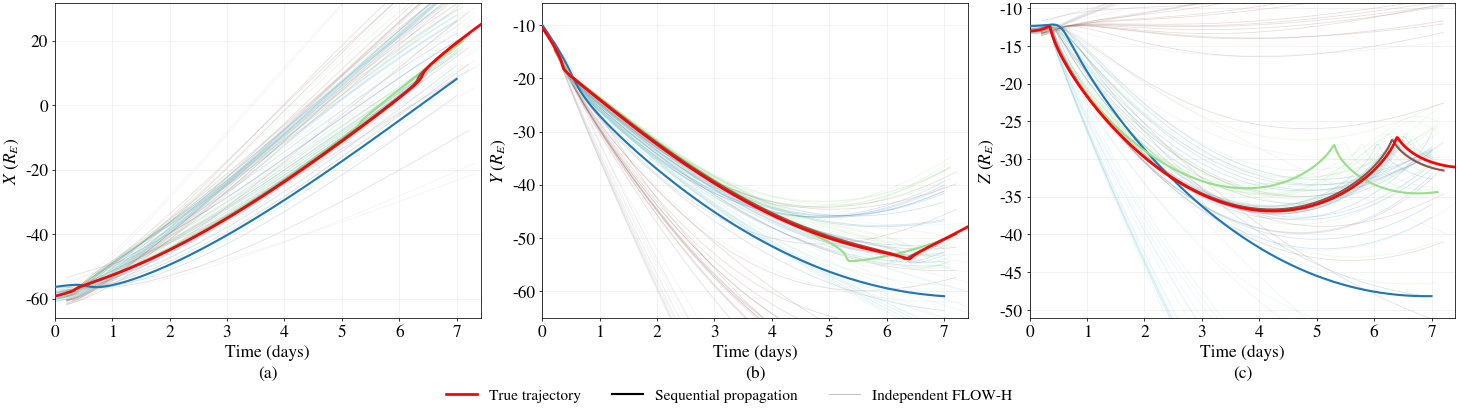}
    \caption{Seven-day forward propagation of the sequential
state estimates and the independently generated FLOW-H
candidates in the ECI reference frame. The different
colors identify the successive observation tracklets,
while the red line denotes the true trajectory.}
    \label{fig:sequential_propagation}
\end{figure*}
The corresponding
trajectories are also visualized in three-dimensional
space in Fig.~\ref{fig:sequential_3d}. 
\begin{figure}[!tbp]
    \centering
    \includegraphics[width=0.5\linewidth]{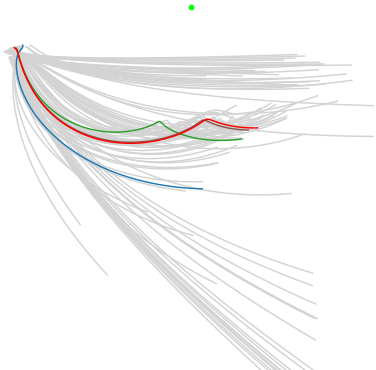}
    \caption{Three-dimensional representation of the
propagated trajectories reported in
Fig.~\ref{fig:sequential_propagation}. The sequential
estimates (colored lines) and the independently
generated FLOW-H trajectories (grey lines) are
compared with the true target trajectory (red).}
    \label{fig:sequential_3d}
\end{figure}Despite the
absence of an additional nonlinear correction procedure,
the sequential estimates exhibit favorable agreement
with the target trajectory over the considered
propagation horizon. Although limited to an individual example, these preliminary results suggest the potential applicability
of conditional generative models within online OD
architectures, particularly in combination with
particle filtering and more advanced sequential
estimation techniques. 
A systematic investigation of these possibilities
is left to future work.
\section{Conclusion}
\label{sec:conclusions}
In this work, a generative framework for angles-only Orbit Determination in the cislunar environment has been proposed. It has been shown that a Normalizing Flow model trained to approximate the conditional probability distribution of the target state given an observation tracklet can generate statistically consistent initial state hypotheses. The representation of both the target state and the conditioning vector exploits the underlying geometry of the OD problem, facilitating the approximation of the conditional probability distribution and the generation of accurate state estimates. This is particularly relevant in the cislunar environment, where the sensitivity of many orbital solutions in the CR3BP to perturbations in their initial conditions can lead to substantially different estimation outcomes depending on the quality of the initial guess. As a consequence, the generation of suitable initial state estimates constitutes a fundamental problem in its own right, independently of the choice of the subsequent refinement algorithm. The numerical assessment presented in this work has therefore focused on a comparison with the consolidated QA-AR approach adapted from Liu et al.~\cite{liu_initial_2024}, selected as a representative state-of-the-art initialization strategy. The generative framework introduces a fundamentally different paradigm for initial state inference: rather than identifying candidate states through the exploration of a prescribed admissible region, it directly generates statistically informed state hypotheses by sampling the learned conditional probability distribution. Furthermore, the proposed formulation does not require the explicit construction of admissibility bounds or the assumption of a fixed attributable during candidate generation. The numerical results demonstrated the effectiveness of this approach, yielding substantially more accurate initial state estimates than QA-AR and preserving this advantage following NLSE refinement. These results support the adoption of conditional generative modeling as an alternative to conventional initialization strategies for cislunar IOD. The generative estimator is independent of the choice of the subsequent refinement algorithm: its integration with alternative IOD refinement techniques could therefore be investigated and validated in future work. The adoption of a generative approach, rather than a conventional ML regression model, is motivated by the potential non-uniqueness of the angles-only IOD solution and the consequent need to accommodate multiple plausible state hypotheses. Furthermore, prior knowledge of the orbital environment is implicitly encoded within the learned conditional distribution, allowing inference to be performed without requiring prior identification of the specific orbital family or, more generally, of the dynamical regime in which the observed object operates.

Beyond the generation of multiple state hypotheses, a further advantage of the proposed framework lies in the probabilistic characterization of the target state, whereby uncertainty quantification is naturally integrated into the estimation process through direct sampling of the learned conditional distribution. Particular attention has therefore been devoted to assessing the calibration of the model in the latent space, providing evidence of the statistical consistency of the learned distribution on previously unseen orbital solutions. The potential extension of the proposed framework to sequential OD has also been investigated, exploiting both the probabilistic nature of the generative model and the dynamical coherence of the generated state hypotheses. 

Further investigations should address the generalization capabilities of the proposed framework beyond the orbital regimes considered in this work, as well as its performance under more realistic dynamical models and observation scenarios. A broader comparative assessment against alternative IOD methodologies would also be valuable in further establishing the relative benefits and limitations of the generative formulation. Particular attention should be devoted to the extension of the probabilistic framework to sequential OD, for which the encouraging preliminary results presented in this work provide a motivation for further investigation.

Overall, the results presented in this work demonstrate the potential of Generative Artificial Intelligence as a tool for addressing inverse problems in astrodynamics. The ability to directly generate and probabilistically characterize plausible orbital states from limited observational information represents a promising capability for cislunar Space Situational Awareness, where the dynamical characteristics of newly observed objects may not be known a priori. The present work provides a methodological foundation for exploiting generative modeling in this context, extending its role in astrodynamics from the generation of dynamical solutions to their inference from observational data.






\bibliography{sample}

\end{document}